\documentclass{article} 
\usepackage{iclr2027_conference,times}
\usepackage{graphicx} 

\usepackage{amsmath,amsfonts,bm}

\def\eqref#1{equation~\ref{#1}}

\def\1{\bm{1}}

\DeclareMathAlphabet{\mathsfit}{\encodingdefault}{\sfdefault}{m}{sl}
\SetMathAlphabet{\mathsfit}{bold}{\encodingdefault}{\sfdefault}{bx}{n}

\usepackage[table]{xcolor}
\definecolor{bestgreen}{rgb}{0.75, 0.92, 0.75}
\definecolor{midgreen}{rgb}{0.88, 0.96, 0.88}
\definecolor{badred}{rgb}{0.98, 0.80, 0.80}
\definecolor{midred}{rgb}{1.0, 0.92, 0.92}

\usepackage{float}
\usepackage{hyperref}
\usepackage{url}
\usepackage{wrapfig}
\usepackage{xspace}
\usepackage{booktabs} 
\usepackage{makecell}
\usepackage{arydshln}
\usepackage{multirow} 
\usepackage{placeins}
\newcommand{\method}{TRACE\xspace}
\newcommand{\alignmodule}{Complementary Dual-Subspace Alignment\xspace}

\newcommand{\rev}[1]{#1}

\title{Rethinking EEG-to-Image Decoding: From Fine-Grained Temporal Encoding to Hierarchy-Consistent Design}

\author{Yuchen Wang$^{1,2,}$\thanks{Equal contribution.}\;, Yu Guo$^{1,}$\footnotemark[1]\;, Haonan Wang$^{1}$, Jingyu Lu$^{1,2}$, Xiaomeng Li$^{1,2,}$\thanks{Corresponding author.} \\
\normalfont $^{1}$The Hong Kong University of Science and Technology \\
\normalfont $^{2}$Shenzhen Loop Area Institute \\
\normalfont \texttt{ywangzi@connect.ust.hk, eexmli@ust.hk}
}

\iclrfinalcopy 
\begin{document}
\maketitle

\begin{abstract}
Existing EEG-to-image methods commonly use specialized encoders, cross-modal alignment, and generative decoders, but it remains unclear what each stage actually requires or whether added model complexity helps. In this work, we systematically revisit each stage of this common pipeline and introduce \method (\textbf{T}emporal \textbf{R}esolution-\textbf{A}ware \textbf{C}omplementary \textbf{E}EG Decoding) based on our analysis. At the \textbf{encoder level}, controlled comparisons reveal a counterintuitive trend where a minimal MLP outperforms Transformer-based and large pretrained baselines; our further analysis shows that decoding performance depends strongly on \emph{fine-grained temporal encoding}, whereas increasing encoder capacity provides no systematic benefit. At the \textbf{alignment and decoder levels}, our analysis identifies unclear separation of level-specific evidence and hierarchical conditioning mismatches. We therefore propose \emph{Complementary Dual-Subspace Alignment} to organize high-level and low-level visual cues into complementary subspaces, alongside \emph{Hierarchy-Consistent Injection} to route them through a coarse-to-fine visual autoregressive (VAR) generator. On THINGS-EEG, \method achieves state-of-the-art retrieval and reconstruction performance. Averaged across ten subjects, it achieves the highest Top-1/Top-5 retrieval accuracy (77.5\%/96.2\%) and improves six of seven reconstruction metrics over prior methods.
Code is available at \url{https://github.com/xmed-lab/TRACE}.
\end{abstract}

\begin{figure}[ht]
  \centering
  \includegraphics[width=\textwidth]{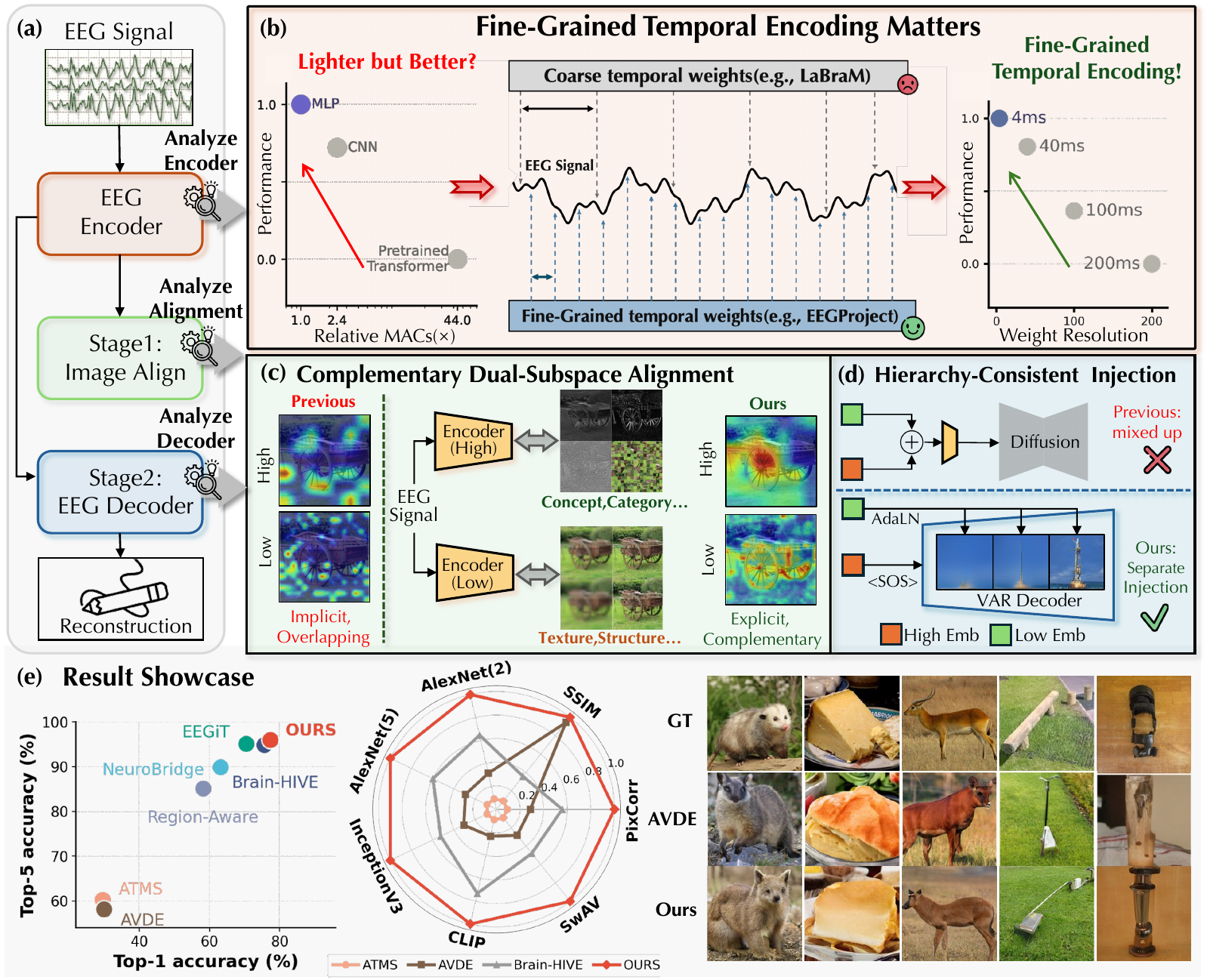}
  \caption{\textbf{From analysis to design.}
  (a) Common EEG-to-image pipeline, comprising encoder, alignment, and decoder stages.
  (b) Controlled encoder analysis shows that a simple MLP achieves higher
  performance than the tested CNN and pretrained Transformer encoders.
  Further analysis attributes this reversal to
  \emph{fine-grained temporal encoding} rather than model capacity.
  (c) EEG-CAM comparisons reveal overlapping level-specific responses in
  Brain-HIVE~\citep{zheng2026hierarchical};
  \alignmodule yields a cleaner separation of high- and low-level evidence
  (\rev{qualitative illustration;} Appendix~\ref{app:eegcam_comparison}). (d) \emph{Hierarchy-Consistent Injection}
  uses VAR's coarse-to-fine hierarchy to route each subspace to its corresponding decoder stage.
  (e) Retrieval and reconstruction comparisons with
  AVDE~\citep{dai2026avde}, ATM~\citep{li2024visual},
  and Brain-HIVE~\citep{zheng2026hierarchical}.}
  \label{fig:Intro}
\end{figure}

\section{Introduction}

Decoding perceived visual content from non-invasive brain activity is a central goal in
brain--computer interfaces (BCIs). Electroencephalography (EEG) is particularly compelling for
this task due to its millisecond temporal resolution, low cost, and portability. Current visual
EEG decoding focuses on two primary objectives: image retrieval from a candidate
pool~\citep{song2024decoding} and pixel-level reconstruction~\citep{li2024visual,
bai2024dreamdiffusion}. Both tasks remain challenging due to low signal-to-noise ratios and the
substantial domain gap between EEG signals and natural image spaces. To bridge this
gap, current methods have converged on a common pipeline (Fig.~\ref{fig:Intro}a): an EEG encoder produces a representation, an
alignment stage maps it into an image-feature space, and a generative decoder renders the
image from the aligned features.

One prominent trend pursues performance gains through increasingly complex architectures:
convolutional backbones~\citep{lawhern2018eegnet, song2024decoding}, Transformer-based
encoders~\citep{li2024visual, zhou2026eegit}, large pretrained EEG
models~\citep{jiang2024labram}, and multi-scale generative decoders~\citep{tian2024var,
dai2026avde}, implicitly assuming that higher capacity extracts more usable signal from noisy EEG.
Module-replacement ablations are common in this
literature~\citep{li2024visual, dai2026avde, zheng2026hierarchical, zhang2026neurobridge}, but the
comparison serves only to select the best-performing option; which property of the EEG
representation drives the difference is left unanalyzed. We therefore systematically analyze each
stage of the common pipeline.

We first analyze the \textbf{encoder}, where controlled replacement produces the largest performance
changes. Benchmarks across representative architectures---MLP-based
EEGProject~\citep{wu2025bridging}, convolutional TSConv~\citep{song2024decoding},
Transformer-based ATM~\citep{li2024visual}, and pretrained LaBraM~\citep{jiang2024labram}---reveal
a counterintuitive trend: the simplest MLP encoder outperforms the heavier alternatives
(Fig.~\ref{fig:Intro}b).
In-depth analysis shows that \emph{fine-grained temporal encoding}, the
ability to resolve and exploit fine-grained temporal variations in EEG, strongly influences
decoding performance.

At the \textbf{alignment level}, visual representations contain partially separable semantic and structural information~\citep{cichy2014resolving, dicarlo2012how}.
Our \rev{qualitative} EEG-CAM comparison with Brain-HIVE~\citep{zheng2026hierarchical} reveals overlapping
level-specific responses (Fig.~\ref{fig:Intro}c; Appendix~\ref{app:eegcam_comparison}). This motivates \alignmodule,
which aligns two independent EEG branches with level-specific augmented visual targets to obtain a
cleaner separation of high- and low-level evidence.

At the \textbf{decoder level}, existing methods typically collapse multi-level features into a single condition~\citep{zheng2026hierarchical}, failing to exploit their distinct roles. Although recent work such as AVDE~\citep{dai2026avde} adopts a coarse-to-fine decoder (VAR~\citep{tian2024var}), it still lacks hierarchical conditioning. Resolving this mismatch calls for
\emph{Hierarchy-Consistent Injection} (Fig.~\ref{fig:Intro}d): high-level features initialize the coarse generation
stage, while low-level features guide subsequent refinement. Targeted injection experiments directly validate the effectiveness of this organization.

Based on this analysis, we introduce \method (\textbf{T}emporal
\textbf{R}esolution-\textbf{A}ware \textbf{C}omplementary \textbf{E}EG Decoding), which
instantiates the three findings as one pipeline: a temporally fine-grained encoder, \alignmodule
for complementary high- and low-level subspaces, and \emph{Hierarchy-Consistent Injection}
that routes each subspace to its matching stage of a VAR decoder.
On the THINGS-EEG benchmark~\citep{gifford2022large}, \method achieves state-of-the-art
retrieval and reconstruction performance (Fig.~\ref{fig:Intro}e). Averaged across ten subjects, it leads in Top-1/Top-5
retrieval accuracy and improves six of seven reconstruction metrics over prior methods.

Our contributions:
\textbf{Mechanistic encoder analysis.} We show that fine-grained temporal encoding, rather than
model capacity, strongly influences EEG encoder performance through temporal analyses and
controlled interventions.
\textbf{Analysis-informed design.} We present \method, which aligns independent EEG branches with
complementary high- and low-level visual targets and routes them to matching stages of a VAR
decoder through \emph{Complementary Dual-Subspace Alignment} and
\emph{Hierarchy-Consistent Injection}.
\textbf{Analysis-to-design validation.} Controlled branch-wise retrieval and routing ablations
support the complementarity of the two subspaces and the benefit of hierarchy-consistent injection.
    
\section{Related Work}

\textbf{Brain-to-visual alignment and reconstruction.}
Brain-to-visual decoding commonly begins with cross-modal alignment: an EEG encoder is trained to
match the visual representation of the perceived image for retrieval~\citep{song2024decoding}.
Subsequent work enriches this bridge with softer visual targets or auxiliary priors, including
blur-based supervision~\citep{wu2025bridging}, complementary modalities~\citep{zhang2025cognitioncapturer},
region-aware matching~\citep{zhu2026regionaware}, and self-supervised cognitive priors
~\citep{zhang2026neurobridge}. For pixel-level reconstruction, diffusion-based systems use these
aligned features to condition a powerful image generator~\citep{li2024visual, bai2024dreamdiffusion,
lu2023minddiffuser, fu2025brainvis, lan2023seeing, lopez2025guess, yu2026d2fosa, takagi2023high,
ozcelik2023natural, scotti2023reconstructing, scotti2024mindeye2}, while retrieval-augmented
methods provide additional visual
support~\citep{xie2024brainram, zhu2025brain}. These approaches improve decoding quality, but
often change encoder, alignment, and decoder choices together, making it difficult to determine
which properties of the EEG representation are actually useful.

\textbf{EEG encoder architectures and temporal assumptions.}
The EEG encoder has the least standardized design space in the pipeline: encoders differ not only
in capacity but also in the effective temporal granularity imposed by smoothing, aggregation,
shared filters, and output sampling.
Convolutional models such as EEGNet~\citep{lawhern2018eegnet} and
TSConv~\citep{song2024decoding} use shared temporal filters
and pooling; ATM~\citep{li2024visual} and EEGiT~\citep{zhou2026eegit} introduce patching and
attention; LaBraM~\citep{jiang2024labram} combines temporal compression with large-scale
pre-training; and the simple EEGProject baseline~\citep{wu2025bridging} retains position-specific
time samples through an MLP. Existing studies typically evaluate these choices end to
end, leaving temporal assumptions entangled with architecture and capacity. Neuroscience work shows
that visual codes evolve over time: temporal generalization tests whether a code transfers across
moments~\citep{king2014characterizing}, while studies on brain signals link different temporal stages to
different levels of visual representation~\citep{cichy2014resolving}. These findings motivate
treating \emph{fine-grained temporal encoding} as a distinct design factor rather than a by-product
of architecture or capacity.

\textbf{Hierarchical representations and generation.}
Visual representations contain complementary semantic and structural
information~\citep{dicarlo2012how, yamins2014performance}. MindDiffuser
separates these roles in fMRI decoding~\citep{lu2023minddiffuser}, while Brain-HIVE extracts
multi-level visual features but fuses them into a single alignment token~\citep{zheng2026hierarchical}.
On the generation side, AVDE adopts a coarse-to-fine VAR decoder~\citep{dai2026avde,tian2024var},
but its EEG input remains a single embedding from a heavily pretrained encoder. In contrast,
guided by the encoder analysis, \method uses \alignmodule and assigns the resulting high- and
low-level subspaces distinct roles in coarse-to-fine generation.

\section{Method}
\label{sec:method}

\begin{figure}[t]
  \centering
  \includegraphics[width=0.9\textwidth]{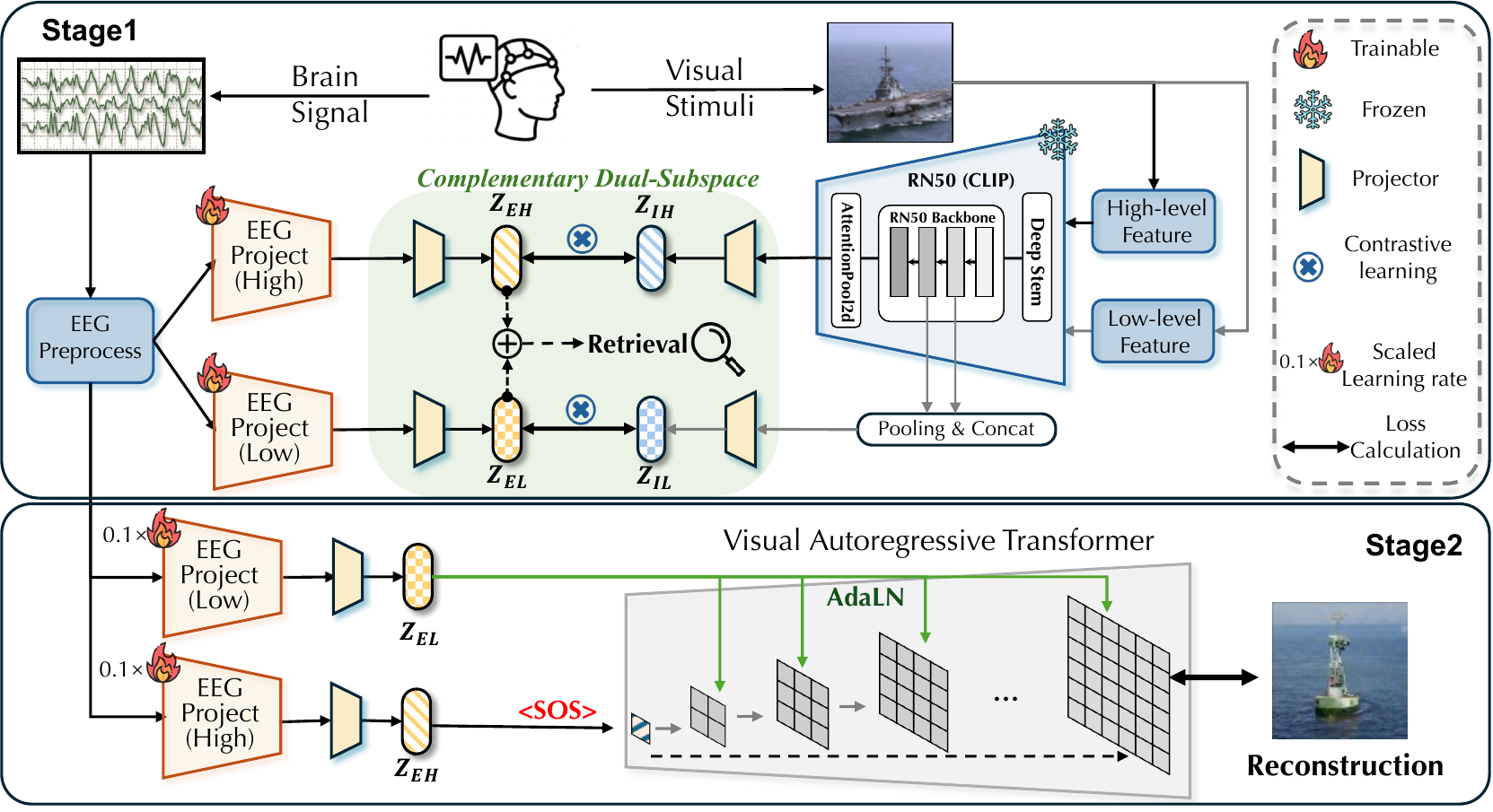}
  \caption{\textbf{Overview of \method.} In Stage 1, \alignmodule maps two EEG branches to complementary high- and
  low-level visual targets. In Stage 2, the high-level branch initializes the
  coarsest VAR scale and the low-level branch modulates generation throughout refinement.
  The final reconstruction model uses the Stage-1 EEGProject encoder, fine-tuned with an
  encoder learning rate scaled by $0.1$.}
  \label{fig:method}
\end{figure}

On paired EEG--image observations $(x_E,x_I)$, \method instantiates each pipeline stage from
our analysis; retrieval evaluates the aligned representation, reconstruction the full pipeline.

\subsection{Encoder: Fine-Grained Temporal Encoding}
\label{sec:encoder_analysis}

To analyze encoder inductive bias, we vary only the EEG encoder while keeping the data, visual
targets, alignment objective, and optimization protocol fixed. We compare four representative
families: the position-preserving MLP EEGProject~\citep{wu2025bridging}, convolutional TSConv
~\citep{song2024decoding}, attention-based ATM~\citep{li2024visual}, and pretrained LaBraM
~\citep{jiang2024labram}. We define \emph{fine-grained temporal encoding} as an encoder's
ability to resolve and exploit fine-grained temporal variations in EEG. We test this capability
using controlled capacity sweeps, temporal generalization and attribution, and bidirectional
interventions that coarsen or restore effective temporal processing; their results and
implementation details are reported in Sec.~\ref{sec:result_encoder} and the appendix.

\textbf{EEGProject encoder used by \method.}
The final system uses two independently instantiated EEGProject branches. Each branch receives
the 17 selected EEG channels over 250 post-stimulus samples, flattens the input to
$17\times250=4250$ dimensions, and applies
\begin{equation}
  y=W_1\operatorname{vec}(x_E)+b_1, \qquad
  f_E(x_E)=\operatorname{LN}\!\left(y+
  \operatorname{Dropout}_{0.3}\!\left(W_2\operatorname{GELU}(y)+b_2\right)\right),
  \label{eq:eegproject}
\end{equation}
where $W_1\in\mathbb{R}^{D\times4250}$ and $W_2\in\mathbb{R}^{D\times D}$. The high-level
and low-level branches use $D_H=1024$ and $D_L=1536$, respectively. There is no convolution,
temporal pooling, or explicit permutation before flattening; thus each branch retains
position-specific weights on the input sample grid. The two branches do not share encoder
parameters; bias dimensions and parameter counts are given in Appendix~\ref{app:encoder_controls}.

\subsection{Alignment: \alignmodule}
\label{sec:align}

Guided by the encoder analysis, \alignmodule uses two independent EEGProject branches,
whose outputs are mapped by separate linear projectors to a common $d=512$ alignment space.

\textbf{Hierarchical visual targets.}
Both targets are extracted from one frozen OpenCLIP RN50 image encoder~\citep{ilharco2021openclip,radford2021clip,he2016resnet}:
\begin{equation}
  v_{IH}=f_{IH}(x_I),
  \qquad
  v_{IL}=f_{IL}(x_I)=\left[\operatorname{GAP}(f_{\mathrm{layer2}}(x_I));
  \operatorname{GAP}(f_{\mathrm{layer3}}(x_I))\right].
  \label{eq:visual_targets}
\end{equation}
Here $f_{IH}$ returns RN50's 1024-dimensional image embedding; $f_{IL}$ concatenates pooled
layer-2 and layer-3 features ($512+1024=1536$ dimensions).
\rev{Layers 2--3 are RN50's mid-level stages, consistent with reports that intermediate visual
features align well with neural signals~\citep{du2026deep}; single-layer targets do not match fusion
(Appendix~\ref{app:layer_depth}).
Diagnostics in Appendix~\ref{app:branch_evidence} indicate that the high-level branch leans toward
global configuration and the low-level branch toward local texture and edges.}

\textbf{Augmentation-pooled alignment.}
For each level $\ast\in\{H,L\}$, training and retrieval use features averaged over
level-specific image transformations:
\begin{equation}
  v_{I\ast}^{\mathrm{aug}}=
  \frac{1}{|\mathcal A_{\ast}|}\sum_{a\in\mathcal A_{\ast}}
  f_{I\ast}\!\left(a(x_I)\right).
  \label{eq:augpool}
\end{equation}
This feature pooling encourages each branch to retain information that is stable within its
level: appearance-degrading transformations are used for the high-level branch, while
edge- and texture-preserving transformations are used for the low-level branch. The exact
transformations and test-time pooling protocol are given in Appendices~\ref{app:alignment_ablations}
and~\ref{app:implementation_details}.

Independent affine projectors define $z_{E\ast}=P_{E\ast}(f_{E\ast}(x_E))$ and
$z_{I\ast}=P_{I\ast}(v_{I\ast}^{\mathrm{aug}})$ in 512 dimensions, where $f_{E\ast}$
is the corresponding encoder in Eq.~\ref{eq:eegproject}. \rev{In the training loss,} only image features are normalized:
$\bar z_{I\ast}=z_{I\ast}/\|z_{I\ast}\|_2$; \rev{with a fixed logit scale, the EEG norm then acts as a
per-sample confidence.}
Each branch has its own parameters and optimizer and is trained with symmetric
InfoNCE~\citep{oord2018infonce, chen2020simclr}; the exact objective and fixed logit scale
are given in Appendix~\ref{app:implementation_details}. Retrieval sums the branch \rev{cosine} scores
\rev{with equal weights, normalizing both EEG and image features}:
\begin{equation}
  s(x_E,x_I)=
  \rev{\frac{z_{EH}^{\mathsf T}\bar z_{IH}}{\|z_{EH}\|_2}+\frac{z_{EL}^{\mathsf T}\bar z_{IL}}{\|z_{EL}\|_2}}.
  \label{eq:retrieval_score}
\end{equation}

\textbf{EEG-CAM diagnostic.}
EEG-CAM visualizes branch-specific image evidence using Grad-CAM~\citep{selvaraju2017gradcam}
on the image-normalized score $S_{\ast}(I)=z_{E\ast}^{\mathsf T}\bar z_{I\ast}(I)$.
It is used only for visualization; the image feature path and map normalization are detailed
in Appendix~\ref{app:eegcam_comparison}.

\subsection{Decoder: Hierarchy-Consistent Injection}
\label{sec:inject}

The high- and low-level subspaces produced by \alignmodule are mapped through separate
linear bridges to different levels of a VAR decoder~\citep{tian2024var}. The high-level
condition seeds the coarsest scale through the start (SOS) token, while the low-level
condition modulates every VAR block through AdaLN~\citep{peebles2023dit}, guiding structure and
local detail during refinement. \rev{Because AdaLN acts at every scale, this is an assignment of
conditioning interfaces rather than a strict early/late division.} This hierarchy-consistent routing preserves their distinct roles
rather than collapsing them into an undifferentiated condition.

Stage 2 is trained with the standard next-scale token cross-entropy of VAR. The visual encoder
and VQ tokenizer~\citep{oord2017vqvae} remain frozen, while the final reconstruction model uses the Stage-1-trained
EEGProject branches and fine-tunes their parameters with a $0.1\times$ learning-rate scale.
Classifier-free guidance~\citep{ho2022cfg} is used at inference. Detailed VAR dimensions,
conditioning schedules, and optimization settings are reported in Appendix~\ref{app:implementation_details}.

\subsection{Data and Training Protocol}
\label{sec:data_protocol}

We evaluate on THINGS-EEG~\citep{gifford2022large} using the standard concept split. Each model
receives a $17\times250$ EEG segment, and the two alignment branches are trained independently
before the VAR decoder is fine-tuned. Stage 2 uses one run per configuration\rev{, except for the
routing comparison in Table~\ref{tab:injection_consistency}, which uses three Stage-2 seeds}.
Dataset preprocessing, optimization, and evaluation details are reported in
Appendix~\ref{app:data_preprocessing} and Appendix~\ref{app:implementation_details}.

\section{Results}
\label{sec:result}

We evaluate the complete system, then ask what makes an EEG encoder effective, whether the
learned subspaces are complementary, and whether they should match the decoder hierarchy.
Unless stated otherwise, retrieval is 200-way intra-subject retrieval on THINGS-EEG, and
reconstruction and mechanism analyses use Subject 8, following prior EEG-to-image work that reports
its main reconstruction comparison on this subject~\citep{li2024visual,dai2026avde}. Per-subject
results for all ten subjects are given in Appendix~\ref{app:all_subject_recon}; full settings and
additional results are in the appendix.

\subsection{Overall Performance and Component Ablations}
\label{sec:overall_results}

\begin{table}[t]
\centering
\caption{\textbf{Reconstruction against the best prior result per metric.} Each ``Best prior''
entry is the best value on that metric from the two strongest prior methods,
Brain-HIVE~\citep{zheng2026hierarchical} and AVDE~\citep{dai2026avde}. Higher is better except
SwAV ($\downarrow$). All entries are evaluated on Subject 8.}
\label{tab:recon}
\resizebox{0.80\columnwidth}{!}{%
\begin{tabular}{lccccccc}
\toprule
 & PixCorr & SSIM & Alex(2) & Alex(5) & Inc. & CLIP & SwAV$\downarrow$ \\
\midrule
Best prior & .2190 & .3960 & .8760 & .9260 & .7880 & .8270 & .5310 \\
\midrule
\textbf{\method} & \textbf{.2907} & \textbf{.3994} & \textbf{.9430} & \textbf{.9697} & \textbf{.8636} & \textbf{.8426} & \textbf{.4625} \\
\bottomrule
\end{tabular}%
}
\end{table}

\begin{figure*}[t]
  \centering
  \includegraphics[width=\textwidth]{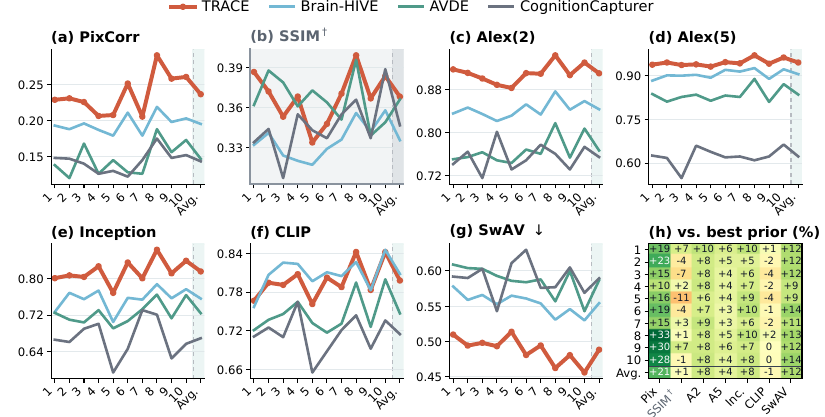}
  \caption{\textbf{Per-subject reconstruction on THINGS-EEG.}
  (a--g) \method against Brain-HIVE~\citep{zheng2026hierarchical},
  AVDE~\citep{dai2026avde}, and CognitionCapturer~\citep{zhang2025cognitioncapturer};
  the $^\dagger$SSIM panel (b) is shaded because SSIM can increase despite degraded reconstruction
  under temporal shifts (Appendix~\ref{app:recon_diagnostics}).
  (h) \method's relative difference (\%) per subject and metric from the best prior result among
  methods reporting all ten subjects.}
  \label{fig:recon_cross_subject}
\end{figure*}

\textbf{For reconstruction,} Table~\ref{tab:recon} summarizes Subject 8 and
Figure~\ref{fig:recon_cross_subject} shows all ten subjects. \method leads every metric on
Subject 8 and, against the best complete prior result per metric, leads PixCorr, AlexNet(2),
AlexNet(5), Inception, and SwAV for all ten subjects; SSIM is mixed but slightly higher on
average, while CLIP improves on three subjects but is slightly lower on average. Qualitative
AVDE comparisons appear in Fig.~\ref{fig:Intro}e and Appendix~\ref{app:avde_qualitative}.
\begin{table*}[t]
\centering
\caption{\textbf{Ten-subject average intra-subject retrieval on THINGS-EEG.} Values are 200-way
Top-1/Top-5 accuracy (\%); \method is averaged over five random seeds and baseline results are as
reported in the respective papers. Per-subject values are provided in Appendix
Table~\ref{tab:retrieval_full}.}
\label{tab:retrieval}
\resizebox{\textwidth}{!}{%
\begin{tabular}{lccccccc}
\toprule
 & \makecell{ATM\\{\scriptsize\citep{li2024visual}}}
 & \makecell{AVDE\\{\scriptsize\citep{dai2026avde}}}
 & \makecell{Region-Aware\\{\scriptsize\citep{zhu2026regionaware}}}
 & \makecell{NeuroBridge\\{\scriptsize\citep{zhang2026neurobridge}}}
 & \makecell{EEGiT\\{\scriptsize\citep{zhou2026eegit}}}
 & \makecell{Brain-HIVE\\{\scriptsize\citep{zheng2026hierarchical}}}
 & \textbf{\method} \\
\midrule
Top-1 & 29.6 & 30.0 & 58.2 & 63.2 & 70.4 & \underline{75.7} & \textbf{77.5} \\
Top-5 & 60.3 & 58.2 & 85.2 & 89.9 & \underline{95.1} & 94.9 & \textbf{96.2} \\
\bottomrule
\end{tabular}%
}
\end{table*}
\textbf{For retrieval,} \method reaches 77.5\% Top-1 and 96.2\% Top-5 averaged over ten subjects and five
seeds, the strongest aggregate result; per-subject values are given in Appendix
Table~\ref{tab:retrieval_full}.
\par\vspace{\parskip}

\begin{table*}[t]
\centering
\caption{\textbf{Component ablation.} Each row removes or replaces one component
while the remaining pipeline is fixed. ``w/o EEGProject'' uses the pretrained LaBraM encoder from
AVDE in place of EEGProject. ``w/o multi-level'' retains two independent EEG branches but aligns
both to high-level visual targets using different augmentation sets. ``w/o VAR'' follows
Brain-HIVE's decoder and injection design.
Reconstruction is evaluated at epoch 150; retrieval is 200-way Top-1/Top-5 where applicable.}
\label{tab:component_ablation}
\resizebox{\textwidth}{!}{%
\begin{tabular}{lccccccc|cc}
\toprule
Configuration & PixCorr & SSIM & Alex(2) & Alex(5) & Inc. & CLIP & SwAV$\downarrow$ & Top-1 & Top-5 \\
\midrule
\textbf{Full \method} & \textbf{.2907} & \textbf{.3994} & \textbf{.9430} & \textbf{.9697} & \textbf{.8636} & \textbf{.8426} & \textbf{.4625} & \textbf{84.20} & \textbf{98.40} \\
w/o EEGProject (LaBraM) & .1693 & .3461 & .7905 & .8311 & .7034 & .6814 & .5738 & 23.50 & 57.50 \\
w/o multi-level (two high branches) & .2722 & .3979 & .9399 & .9671 & .8567 & .8305 & .4677 & 72.00 & 93.50 \\
w/o image augmentation pooling & .2788 & .3976 & .9251 & .9504 & .8385 & .8259 & .4707 & 76.00 & 96.50 \\
w/o VAR (Brain-HIVE/diffusion) & .2436 & .3462 & .9015 & .9426 & .8448 & .8076 & .5004 & -- & -- \\
\bottomrule
\end{tabular}%
}
\end{table*}

The module-wise ablation in Table~\ref{tab:component_ablation} provides the starting point for
our analysis. The ``w/o EEGProject'' row replaces EEGProject with the pretrained LaBraM encoder
used by AVDE while retaining the remaining \method pipeline. The replacement causes by far the
largest degradation in both retrieval and reconstruction.
Using two high-level branches also lowers every reported metric, supporting complementary visual
targets. Removing image augmentation pooling or replacing VAR with the Brain-HIVE diffusion
decoder and injection design likewise reduces reconstruction quality. These component-level results
motivate the following analyses of temporal encoding, complementary alignment, and decoder routing.

\subsection{What Makes an EEG Encoder Effective?}
\label{sec:result_encoder}

\textbf{A counterintuitive encoder ranking.}
We first replace only the encoder while holding the other components fixed. Table~\ref{tab:encoder_comparison} compares four representative
families. The minimal MLP-based EEGProject gives the strongest overall result across the reported
retrieval and reconstruction metrics. It outperforms the convolutional TSConv, attention-based ATM,
and pretrained LaBraM encoders on every reconstruction metric, while ATM is slightly higher on
Top-5 retrieval. LaBraM's low-level
branch is particularly weak, and combining the two branches does not improve Top-1/Top-5 retrieval accuracy over its high-level branch. \rev{Replacing
MVNN with channel-wise z-score keeps EEGProject first and LaBraM last in fused Top-1
(Appendix~\ref{app:zscore}).} The result
is counterintuitive, but it does not yet explain why the simpler model wins.

\begin{table*}[ht]
\centering
\caption{\textbf{Controlled encoder comparison.} Retrieval reports 200-way Top-1
and Top-5 accuracy (\%); all retrieval entries are means over the same five fixed seeds. Reconstruction uses the same downstream
VAR protocol at epoch 150. Higher is better except SwAV ($\downarrow$).}
\label{tab:encoder_comparison}
\resizebox{\textwidth}{!}{%
\begin{tabular}{lcc|ccccccc}
\toprule
Encoder & Top-1 & Top-5 & PixCorr & SSIM & Alex(2) & Alex(5) & Inc. & CLIP & SwAV$\downarrow$ \\
\midrule
EEGProject~\citep{wu2025bridging} & \textbf{84.20} & 98.40 & \textbf{.2907} & \textbf{.3994} & \textbf{.9430} & \textbf{.9697} & \textbf{.8636} & \textbf{.8426} & \textbf{.4625} \\
ATM~\citep{li2024visual} & 81.20 & \textbf{98.80} & .2625 & .3959 & .9252 & .9553 & .8400 & .8251 & .4796 \\
TSConv~\citep{song2024decoding} & 79.30 & 96.20 & .2275 & .3754 & .9077 & .9527 & .8218 & .8090 & .4874 \\
LaBraM~\citep{jiang2024labram} & 23.50 & 57.50 & .1693 & .3461 & .7905 & .8311 & .7034 & .6814 & .5738 \\
\bottomrule
\end{tabular}%
}
\end{table*}
\FloatBarrier

\begin{figure*}[t]
  \centering
  \includegraphics[width=\textwidth]{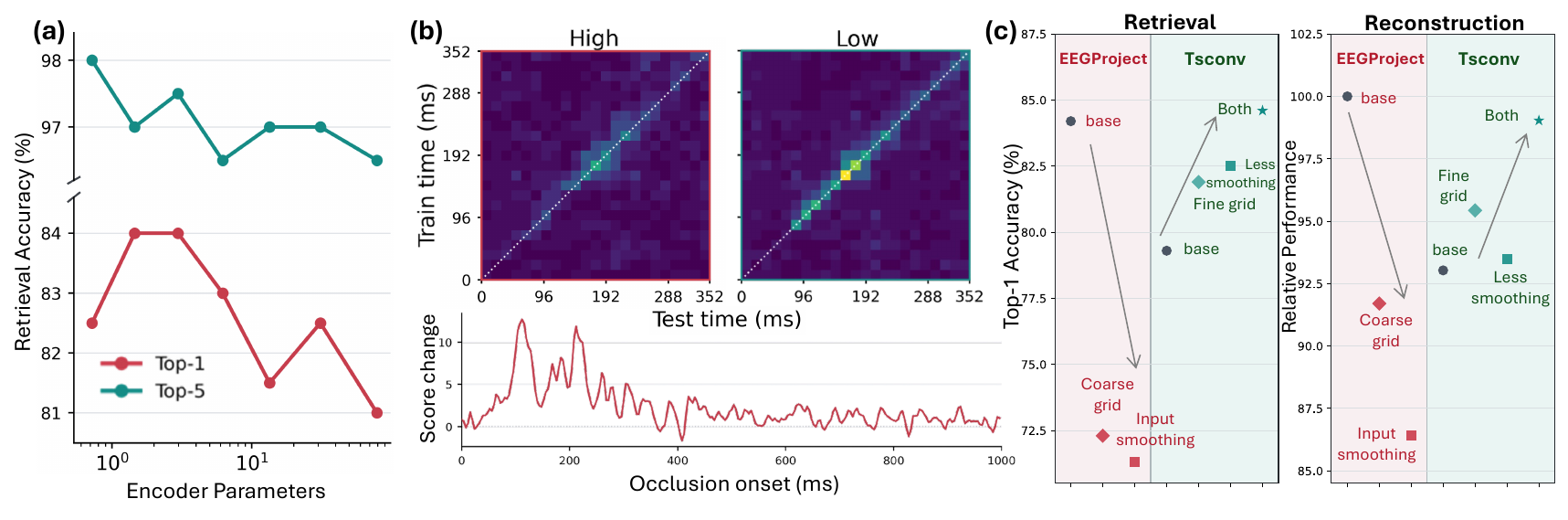}
  \caption{\textbf{Controlled tests of fine-grained temporal encoding.}
  (a) EEGProject capacity sweep shows no monotonic improvement in Top-1/Top-5
  retrieval across tested widths.
  (b) High- and low-level temporal-generalization matrices (top) and the signed
  occlusion curve (bottom) characterize time-dependent EEG evidence.
  (c) Retrieval Top-1 (left) and the relative reconstruction index (right) compare
  EEGProject and TSConv under different smoothing, weight-sharing, pooling-window,
  and stride settings.}
  \label{fig:encoder_triptych}
\end{figure*}

\textbf{Capacity sweep.}
Across the tested widths (64--4096; 0.72M--78.89M parameters), retrieval accuracy shows no
monotonic improvement (Fig.~\ref{fig:encoder_triptych}a). This exploratory sweep does not
identify an optimal width; its configuration is detailed in Appendix~\ref{app:encoder_controls}.
\rev{Removing EEGProject's hidden layer changes Top-1 by only 1.6 points (Linear, 82.6\%;
Table~\ref{tab:linear_comparison}), whereas input smoothing at an identical parameter count
lowers it to 71.3\% (Table~\ref{tab:temporal_interventions}).}

\textbf{The task contains rapidly evolving temporal evidence.}
We next examine the information structure independently of a particular encoder. In
Figure~\ref{fig:encoder_triptych}b, we independently train a Stage-1 EEG--image alignment model
at each temporal location and evaluate it at every other location on a 16-ms grid. The model uses
a single EEG sample at each location. The diagonal concentration is the signature of a
succession of changing neural codes in the temporal-generalization framework
~\citep{king2014characterizing}, and is consistent with rapid representational dynamics reported
for visual recognition~\citep{cichy2014resolving}. This creates a task-level demand for an encoder
that can distinguish nearby temporal variations. The signed EEGProject occlusion curve in
Figure~\ref{fig:encoder_triptych}b provides model-level support: short-window masking produces
localized, non-uniform changes in the matched score; occlusion is defined as the difference between
the original and masked matched scores. We do not interpret its negative values as
polarity reversal, nor use this analysis to infer a sub-16-ms neural timescale; the protocol is in
Appendix~\ref{app:temporal_analysis}.

\textbf{Bidirectional interventions link performance to effective temporal granularity.}
Figure~\ref{fig:encoder_triptych}c tests the explanation in both directions. For EEGProject, we
introduce two TSConv-inspired forms of temporal coarsening. Sharing first-layer weights within
40-ms blocks forces samples in each block to contribute through an aggregate response, simulating
non-overlapping temporal aggregation without altering the stored input. A second control applies
204-ms overlapping input smoothing while retaining a dense 4-ms grid. Across five seeds, either
change lowers mean Top-1 by about 12 points, and both degrade all reconstruction metrics.
Conversely, reducing TSConv's
pooling window limits temporal aggregation, while reducing its stride exposes a denser set of
temporal positions to the downstream readout. Combining both changes raises mean Top-1 from
79.3\% to 84.6\%, reaching a similar level to the five-seed EEGProject reference while improving every
reconstruction metric over the original TSConv. Together, these interventions support effective
temporal granularity as a performance-relevant property across both encoder families. To confirm
consistency across subjects, we repeat these experiments on Subjects 5 and 9 and reach the same
conclusions (Appendix~\ref{app:cross_subject_interventions}). \rev{On the independently recorded
Alljoined-1.6M dataset~\citep{xu2025alljoined}, \method reaches 11.83/26.50\% Top-1 on Subjects 1/14,
versus 7.8/13.5\% for NeuroBridge as reported by~\citet{zhou2026proca}, and 204-ms input smoothing
again lowers Top-1 on both subjects (Appendix~\ref{app:alljoined}).}

\textbf{Temporal alignment versus architectural shift sensitivity.}
Test-time temporal shifts degrade EEGProject's reconstruction performance, but its position-specific
weights make shift sensitivity alone insufficient to establish the importance of fine temporal
alignment. We therefore train the same architecture with random temporal jitter. Wider jitter
windows improve tolerance to test-time shifts while reducing five-seed mean zero-shift retrieval
accuracy, with larger costs emerging at jitter half-widths of 20~ms and above. These results support
the relevance of temporal alignment at the tens-of-milliseconds scale. Detailed reconstruction stress tests and jitter-training controls
are provided in Appendices~\ref{app:recon_diagnostics} and~\ref{app:shift_augmented}, respectively.

\textbf{ATM shares EEGProject's readout head.}
ATM retains EEGProject's projection-head form without temporal pooling, preserving its fine-grained
readout and a similar early-time attribution profile. This shared readout explains why its retrieval
and reconstruction performance stays close to EEGProject. The added iTransformer and convolutional
patch embedding target cross-channel structure, but \rev{the attention design learns little here:
electrode attention remains nearly uniform under both MVNN and z-score inputs, and replacing it with
uniform weights changes fused Top-1 by at most 1.5 points}. Stacking these
components in front of the shared projection head therefore brings no performance gain over
EEGProject; detailed attention diagnostics are provided in
\rev{Appendix~\ref{app:atm_attention}}.

\subsection{Do the Two Subspaces Provide Complementary Evidence?}
\label{sec:result_alignment}

We test whether the two branches of \alignmodule provide complementary evidence. Fusion raises
five-seed mean Top-1 retrieval accuracy to 84.20\%, compared with 71.20\% for the high-level branch
and 77.60\% for the low-level branch (Appendix Table~\ref{tab:alignment_branch_retrieval}). It also
outperforms two independently trained high-level branches (Table~\ref{tab:component_ablation}),
supporting the benefit of complementary high/low targets over a same-level ensemble.
\rev{A smaller equal-width H+L model (83.20$\pm$1.68\%) also exceeds a capacity-matched pair of
low-level branches (74.10$\pm$2.27\%), so the gain is not explained by width or parameter count
(Appendix~\ref{app:capacity_controls}).}

\begin{figure*}[t]
  \centering
  \includegraphics[width=\textwidth]{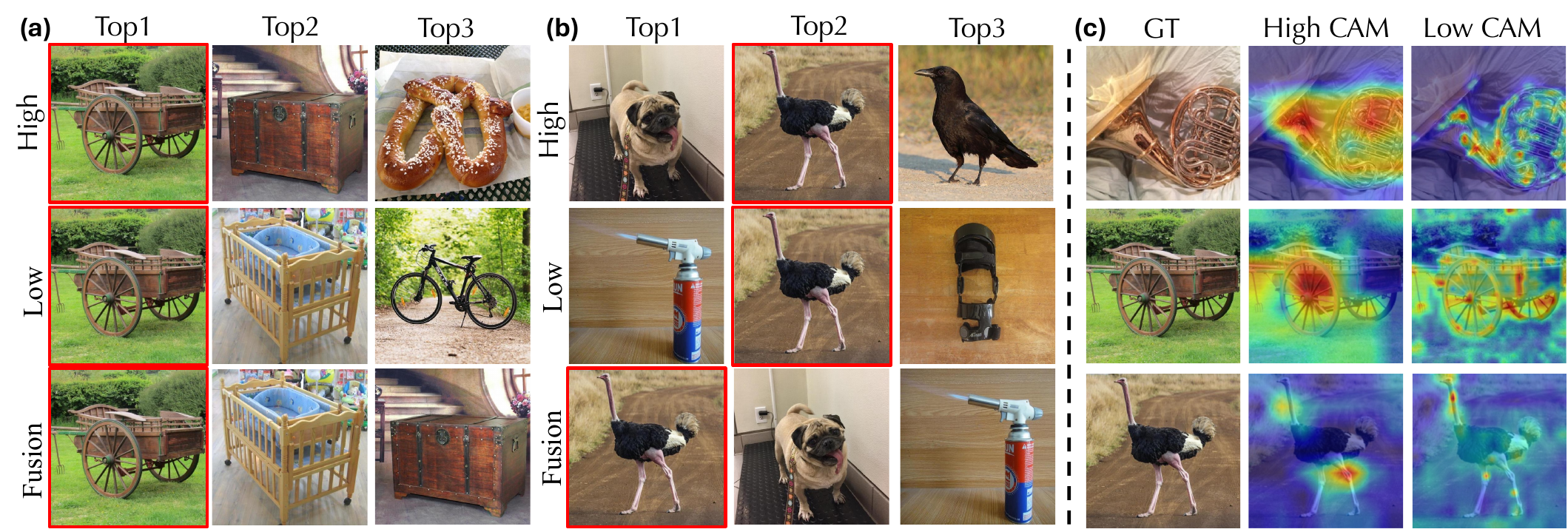}
  \caption{\textbf{Complementary level-specific evidence from \alignmodule.} (a) Both branches
  retrieve the ground-truth image at Top-1, but rank different subsequent candidates: the
  high-level branch favors semantically related images, whereas the low-level branch favors
  images sharing local structure such as fences and wheels. (b) The high-level branch favors
  semantically related animals, while the low-level branch follows the target's elongated,
  curved structure; combining these complementary cues recovers the ground truth at Top-1.
  (c) EEG-CAM visualizations show distinct image-space emphasis for the two branches.}
  \label{fig:alignment_analysis}
\end{figure*}

The retrieval examples and EEG-CAM maps in Figure~\ref{fig:alignment_analysis} \rev{qualitatively}
illustrate complementary high- and low-level emphasis. The cross-method CAM comparison in
Appendix~\ref{app:eegcam_comparison} illustrates more distinct branch-specific emphasis, while further
augmentation controls are reported in Appendix~\ref{app:alignment_ablations}.
\rev{Perturbations of the visual targets and of the deployed retrieval pipeline suggest that the
high-level branch leans toward global configuration and the low-level branch toward local texture
and edges (Appendix~\ref{app:branch_evidence}).}

\subsection{Does Hierarchy-Consistent Injection Matter?}
\label{sec:result_decoder}

Prior decoders often collapse multi-level features into one condition. We test whether
hierarchy-matched routing improves reconstruction. Table~\ref{tab:injection_consistency}
compares the proposed assignment with single-embedding, swapped-routing, and
undifferentiated-fusion controls; the first two rows directly compare complementary dual conditions
with one high-level embedding reused at both routes.

\begin{table}[t]
\centering
\caption{\textbf{Decoder injection consistency.} Reconstruction metrics for the
proposed hierarchy-consistent routing and three controls: single-embedding, swapped, and
undifferentiated conditioning. \rev{Mean$_{\pm\text{SD}}$ over three Stage-2 seeds.}}
\label{tab:injection_consistency}
\resizebox{0.9\columnwidth}{!}{%
\begin{tabular}{lccccccc}
\toprule
Routing & PixCorr & SSIM & Alex(2) & Alex(5) & Inc. & CLIP & SwAV$\downarrow$ \\
\midrule
High$\rightarrow$SOS, Low$\rightarrow$AdaLN & \textbf{.2861}$_{\pm.0049}$ & \underline{.3974}$_{\pm.0024}$ & \textbf{.9401}$_{\pm.0037}$ & \textbf{.9657}$_{\pm.0049}$ & \textbf{.8689}$_{\pm.0141}$ & \textbf{.8445}$_{\pm.0017}$ & \textbf{.4584}$_{\pm.0060}$ \\
High$\rightarrow$SOS+AdaLN & \underline{.2687}$_{\pm.0033}$ & .3928$_{\pm.0015}$ & .9281$_{\pm.0012}$ & .9625$_{\pm.0040}$ & .8431$_{\pm.0018}$ & .8063$_{\pm.0019}$ & .4694$_{\pm.0011}$ \\
Swapped routes & .2670$_{\pm.0018}$ & .3943$_{\pm.0025}$ & .9311$_{\pm.0040}$ & .9653$_{\pm.0018}$ & .8438$_{\pm.0028}$ & .8166$_{\pm.0031}$ & .4664$_{\pm.0027}$ \\
High+Low$\rightarrow$both & .2572$_{\pm.0022}$ & \textbf{.4002}$_{\pm.0010}$ & \underline{.9363}$_{\pm.0010}$ & \underline{.9656}$_{\pm.0012}$ & \underline{.8453}$_{\pm.0024}$ & \underline{.8292}$_{\pm.0012}$ & \underline{.4639}$_{\pm.0004}$ \\
\bottomrule
\end{tabular}%
}
\end{table}

Proposed \emph{Hierarchy-Consistent Injection} gives the strongest overall reconstruction
result and leads on six of seven metrics; the ``High+Low$\rightarrow$both'' control is slightly
higher only on SSIM. This control mirrors the undifferentiated fusion used by prior multi-level
methods and yields weaker overall performance. Reusing one high-level embedding or swapping the
routes also underperforms the complementary assignment. These results support preserving the
distinct roles of the two conditions through hierarchy-matched routing.
\rev{Seed variation is small, and the proposed routing also leads on six of
seven metrics on Subject 6 (Appendix~\ref{app:routing_s6}); for SSIM, see the diagnostic in
Appendix~\ref{app:recon_diagnostics}.}
Training ablations are reported in Appendix~\ref{app:decoder_ablations}.

\section{Conclusion}
\label{sec:conclusion}

In this work, we conduct a systematic rethinking of visual EEG-to-image decoding as an
analysis-to-design problem. By revisiting the encoder, alignment, and decoder stages separately,
we find that fine-grained temporal encoding, rather than model size, is central to the encoder
comparison. Controlled interventions show that performance degrades when aggregation, smoothing,
or coarse output sampling reduces effective temporal granularity. Guided by this diagnosis,
we present \method, which aligns high- and low-level EEG evidence in complementary subspaces
and routes them to matching stages of a VAR decoder. Across ten subjects, \method achieves the best
average retrieval and strongest overall reconstruction in our reported comparisons.

\bibliography{main}
\bibliographystyle{iclr2027_conference}
\clearpage
\appendix
\section{Additional Experimental Details and Results}
\label{sec:appendix}

\subsection{Dataset and EEG--Image Preprocessing}
\label{app:data_preprocessing}

We use the publicly released THINGS-EEG EEG--image pairs under the standard
subject-wise concept split: 1,654 training concepts and 200 held-out test concepts
for each of ten subjects. Each training image is presented four times and each test
image 80 times; repetitions of the same image are averaged before training and
evaluation, yielding 16,540 training pairs and 200 test pairs per subject. Following
the NeuroBridge preprocessing protocol, EEG is band-pass filtered to 0.1--100~Hz,
baseline-corrected with the preceding 200~ms, segmented from 0 to 1,000~ms after
stimulus onset, and downsampled from 1,000 to 250~Hz~\citep{zhang2026neurobridge}. We use MVNN normalization and
the 17 posterior channels P7, P5, P3, P1, Pz, P2, P4, P6, P8, PO7, PO3, POz, PO4,
PO8, O1, Oz, and O2. Thus, each model input is a $17\times250$ EEG segment paired
with its corresponding ground-truth image.

\subsection{Implementation Details}
\label{app:implementation_details}

EEGProject maps the flattened $17\times250=4250$-dimensional input to 1024 dimensions
for the high-level branch and 1536 dimensions for the low-level branch;
both branches are then projected to the shared 512-dimensional alignment space. The VAR
decoder uses width 1024, depth 16, and 16 attention heads. Its two condition bridges map to
1024 dimensions, with the high-level condition injected at SOS and the low-level condition
injected through AdaLN. The frozen VQVAE tokenizer uses a downsampling factor of 16, and
the VAR decoder generates $256\times256$ RGB reconstructions. Stage 1 uses two independent
AdamW optimizers (one per branch),
learning rate $10^{-4}$, betas $(0.9,0.999)$, weight decay $10^{-4}$, batch size 1024,
and the fixed logit scale defined below. The high- and low-level checkpoints are fixed
at epochs 60 and 100, respectively. Stage 2 uses AdamW with betas $(0.9,0.95)$, learning
rate $2\times10^{-4}$, weight decay $0.05$, batch size 32, and linear warmup over 20 epochs
followed by cosine decay; the Stage-1 encoders use a $0.1\times$ learning-rate scale.
We report the epoch-150 reconstruction checkpoint. Classifier-free condition dropout is
$0.1$, maximum inference guidance scale is $1.5$, and VAR token loss uses label smoothing $0.1$.
Image-feature pooling averages four high-level augmentations (Gaussian blur, Gaussian noise,
low resolution, and mosaic) or four low-level augmentations (Gabor maximum response, gradient
X, LBP texture, and patch shuffling).

\paragraph{Stage-1 alignment and retrieval.}
Stage-1 EEG augmentation applies a five-sample moving average
independently to each channel with probability $0.3$, once after trial averaging at dataset
initialization; boundary windows are truncated. No EEG augmentation is applied at test time or in Stage 2.

The four projectors $P_{E\ast}$ and $P_{I\ast}$ are independent affine layers with bias:
both high-level projectors map $1024\to512$, and both low-level projectors map $1536\to512$.
They contain no activation, residual block, or normalization. After projection, only image
features are L2-normalized \rev{in the training loss; at retrieval, both EEG and image features are
L2-normalized (Eq.~\ref{eq:retrieval_score})}.
For a batch of $B$ paired samples, define the branch logits
$Q_{\ast,ij}=\gamma z_{E\ast,i}^{\mathsf T}\bar z_{I\ast,j}$. The symmetric objective is
\begin{equation}
  \mathcal L_{\ast}=-\frac{1}{2B}\sum_{i=1}^{B}
  \left[\log\frac{\exp Q_{\ast,ii}}{\sum_{j=1}^{B}\exp Q_{\ast,ij}}
  +\log\frac{\exp Q_{\ast,ii}}{\sum_{j=1}^{B}\exp Q_{\ast,ji}}\right],
  \qquad \ast\in\{H,L\}.
  \label{eq:infonce}
\end{equation}
The diagonal entries are paired positives and the off-diagonal entries are in-batch negatives.
Both branches use the same fixed multiplier
$\gamma=\operatorname{softplus}(\log(1/0.07))\approx2.727$, equivalent to a temperature
of $1/\gamma\approx0.367$. Thus, $0.07$ is the initialization argument, not the effective
temperature; the logit-scale parameter is not learned. Each branch optimizes its own objective
with a separate optimizer. There is no auxiliary MSE or text-alignment loss.

Training and test-time retrieval both use the augmentation-pooled image features in
Eq.~\ref{eq:augpool}: four transformations per branch are averaged with equal weights,
without an identity (untransformed-image) term. The transformation parameters and cached
random draws are described in Appendix~\ref{app:alignment_ablations}. Test evaluation enables
\texttt{--image\_test\_aug}; omitting this non-default flag selects the untransformed image
features instead. Retrieval uses the \rev{equal-weight cosine} sum in Eq.~\ref{eq:retrieval_score},
without additional branch calibration. \rev{Normalizing only the image features at retrieval, so that
EEG norms weight the two branches, gives 84.30$\pm$1.10/98.50$\pm$0.50\% Top-1/Top-5 versus
84.20$\pm$0.91/98.40$\pm$0.42\% (Subject 8, five seeds); implicit norm weighting therefore has little
effect.}

\paragraph{Reconstruction metrics.}
Following prior EEG-to-image studies~\citep{li2024visual,dai2026avde,zheng2026hierarchical},
we evaluate the similarity between each reconstructed image and its corresponding
ground-truth stimulus using seven complementary metrics. PixCorr measures pixelwise
correlation, while SSIM measures structural similarity~\citep{wang2004ssim}; these
serve as low-level fidelity measures. AlexNet(2), AlexNet(5), InceptionV3, and CLIP
measure feature-level or semantic similarity using pretrained visual networks.
Following the two-way identification protocol used in prior work, these feature-based
scores are computed as bidirectional retrieval scores between reconstructed and
ground-truth images. SwAV is reported as the average correlation distance between
SwAV-ResNet50 features~\citep{caron2020swav}, for which lower values indicate better
agreement. Thus, higher values are better for PixCorr, SSIM, AlexNet(2), AlexNet(5),
InceptionV3, and CLIP, whereas lower values are better for SwAV. These reconstruction
metrics are distinct from 200-way retrieval accuracy: reconstruction compares each
generated image with its paired ground-truth stimulus, while retrieval evaluates
whether the correct concept is ranked among a 200-image candidate set.
\rev{Each averaged test EEG yields one reconstruction (200 images per evaluation) with a fixed
sampling seed, CFG scale 1.5, top-$k$ 900, and top-$p$ 0.95; there is no best-of-$N$ selection.}

\paragraph{Classifier-free guidance.}
The high- and low-level conditions are independently zeroed with probability $0.1$ during
training. At inference, the conditional and all-zero unconditional predictions are combined
at scale $i$ as
\begin{equation}
  \mathbf{u}_i^{\mathrm{CFG}}=(1+t_i)\mathbf{u}_i^{\mathrm{cond}}
  -t_i\mathbf{u}_i^{\mathrm{uncond}}, \qquad
  t_i=1.5\,\frac{i}{K-1},
  \label{eq:cfg}
\end{equation}
where $\mathbf{u}_i$ denotes token logits, $K$ is the number of VAR scales, and
$i=0,\ldots,K-1$. Guidance therefore increases linearly from $0$ at the coarsest scale
to $1.5$ at the final scale.

\begin{figure}[H]
\centering
\includegraphics[width=0.7\columnwidth]{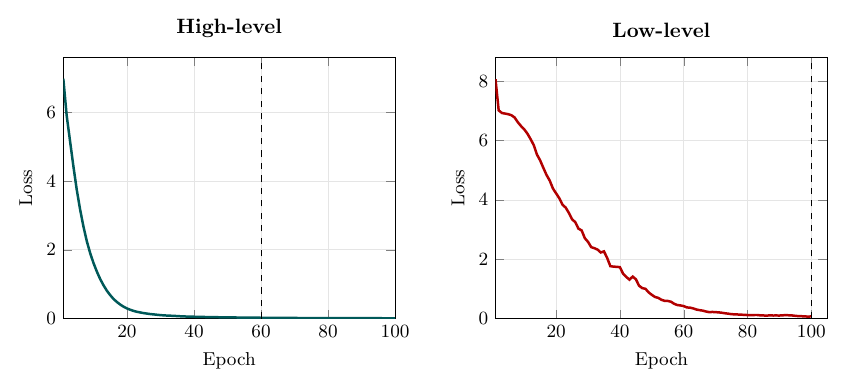}
\caption{\textbf{Stage-1 training-loss curves.} The vertical markers denote the fixed checkpoints
used for the high-level (60 epochs) and low-level (100 epochs) branches.}
\label{fig:stage1_loss_curves}
\end{figure}

\paragraph{Fixed Stage-1 checkpoints.}
The dataset provides training and test concepts but no validation split. We therefore fixed the
Stage-1 training budgets from the training-loss curves rather than selecting epochs using test
performance. The high-level and low-level branches use fixed training budgets of 60 and 100 epochs,
respectively, by which point their training losses have largely plateaued. These budgets
are fixed across subjects and random seeds. Epochs were fixed based on the convergence of the
training losses; test performance was not used for checkpoint selection to avoid information
leakage. The curves used to set the budgets are shown in Fig.~\ref{fig:stage1_loss_curves}.

\subsection{Complete Retrieval Results}

\begin{table*}[t]
\centering
\caption{\textbf{Per-subject intra-subject retrieval on THINGS-EEG.} Results are 200-way
Top-1/Top-5 accuracy (\%). Each subject is evaluated independently; \method entries are averaged
over five random seeds and baseline results are as reported in the respective papers. Best per
column is shown in \textbf{bold} and second best is \underline{underlined}.}
\label{tab:retrieval_full}
\resizebox{\textwidth}{!}{%
\begin{tabular}{ll|cccccccccc|c}
\toprule
Method & & Sub 1 & Sub 2 & Sub 3 & Sub 4 & Sub 5 & Sub 6 & Sub 7 & Sub 8 & Sub 9 & Sub 10 & Avg. \\
\midrule
\multirow{2}{*}{\makecell[l]{ATM\\\citep{li2024visual}}} & Top-1 & 24.0 & 27.0 & 34.0 & 28.0 & 23.5 & 26.0 & 28.0 & 39.5 & 30.0 & 35.5 & 29.6 \\
 & Top-5 & 57.0 & 55.0 & 59.5 & 61.5 & 51.0 & 60.0 & 63.0 & 70.5 & 55.5 & 70.0 & 60.3 \\
\midrule
\multirow{2}{*}{\makecell[l]{AVDE\\\citep{dai2026avde}}} & Top-1 & 25.0 & 24.1 & 27.5 & 29.8 & 25.4 & 33.5 & 27.4 & 41.7 & 26.1 & 39.5 & 30.0 \\
 & Top-5 & 55.2 & 51.0 & 58.6 & 54.7 & 50.3 & 60.3 & 55.2 & 71.3 & 52.1 & 73.0 & 58.2 \\
\midrule
\multirow{2}{*}{\makecell[l]{Region-Aware\\\citep{zhu2026regionaware}}} & Top-1 & 61.0 & 56.0 & 56.5 & 57.0 & 46.5 & 56.5 & 58.5 & 75.0 & 50.0 & 65.0 & 58.2 \\
 & Top-5 & 87.0 & 81.5 & 87.5 & 84.5 & 74.5 & 87.0 & 86.0 & 91.5 & 80.0 & 92.0 & 85.2 \\
\midrule
\multirow{2}{*}{\makecell[l]{NeuroBridge\\\citep{zhang2026neurobridge}}} & Top-1 & 50.0 & 63.2 & 61.6 & 61.4 & 54.8 & 69.7 & 62.7 & 71.2 & 64.0 & 73.6 & 63.2 \\
 & Top-5 & 77.6 & 90.6 & 91.1 & 90.0 & 85.0 & 92.9 & 88.8 & 95.1 & 91.0 & 97.1 & 89.9 \\
\midrule
\multirow{2}{*}{\makecell[l]{EEGiT\\\citep{zhou2026eegit}}} & Top-1 & \textbf{82.3} & 73.7 & 67.5 & 64.9 & 55.9 & 66.8 & 70.2 & \textbf{84.8} & 51.7 & 86.5 & 70.4 \\
 & Top-5 & \textbf{97.6} & \underline{97.9} & \underline{95.7} & \underline{93.5} & \underline{91.3} & 92.0 & \textbf{98.1} & \textbf{98.6} & 87.3 & \textbf{99.4} & \underline{95.1} \\
\midrule
\multirow{2}{*}{\makecell[l]{Brain-HIVE\\\citep{zheng2026hierarchical}}} & Top-1 & 64.3 & \underline{76.3} & \textbf{74.0} & \underline{67.0} & \textbf{68.0} & \underline{81.5} & \underline{76.8} & \textbf{84.8} & \textbf{76.8} & \underline{87.3} & \underline{75.7} \\
 & Top-5 & 88.8 & 95.3 & 95.0 & 91.8 & \textbf{91.5} & \underline{96.3} & \underline{96.8} & \underline{98.5} & \underline{95.8} & \underline{99.3} & 94.9 \\
\midrule
\multirow{2}{*}{\textbf{\method}} & Top-1 & \underline{73.6} & \textbf{77.0} & \underline{73.0} & \textbf{74.6} & \underline{65.9} & \textbf{84.2} & \textbf{77.9} & \underline{84.2} & \underline{75.0} & \textbf{89.2} & \textbf{77.5} \\
 & Top-5 & \underline{93.5} & \textbf{98.4} & \textbf{96.8} & \textbf{95.5} & 90.3 & \textbf{97.9} & 95.9 & 98.4 & \textbf{96.7} & 98.8 & \textbf{96.2} \\
\bottomrule
\end{tabular}%
}
\end{table*}

\subsection{All-Subject Reconstruction Results}
\label{app:all_subject_recon}

Tables~\ref{tab:recon_ours_all}--\ref{tab:recon_cc_all} report the per-subject reconstruction
metrics for \method and four baseline methods. Brain-HIVE~\citep{zheng2026hierarchical} results are taken from its Table 13
(H14+B32+VAE configuration). AVDE~\citep{dai2026avde} values are from its Table 13.
CognitionCapturer values are from Zhang et al.~(2025) Table S1. All baselines
report results on the same THINGS-EEG ten-subject split used by \method.

For ATM~\citep{li2024visual}, the Subject-8 comparison in Table~\ref{tab:recon_subject8}
uses the results reported in Table 1 of the original paper. The per-subject results in
Table~\ref{tab:recon_atm_all} are taken from Table 14(a) of AVDE~\citep{dai2026avde},
and the ATM averages in Table~\ref{tab:recon_avg_all} are computed from those ten entries.
The Subject-8 values differ between these sources; we retain the values as reported in each source.

\begin{table}[H]
\centering
\caption{\textbf{Complete Subject-8 reconstruction comparison.} Baseline results are as reported
in the respective papers. Higher is better except SwAV ($\downarrow$).}
\label{tab:recon_subject8}
\resizebox{\columnwidth}{!}{%
\begin{tabular}{lccccccc}
\toprule
Method & PixCorr & SSIM & Alex(2) & Alex(5) & Inc. & CLIP & SwAV$\downarrow$ \\
\midrule
ATM~\citep{li2024visual} & .1600 & .3450 & .7760 & .8660 & .7340 & .7860 & .5820 \\
CognitionCapturer~\citep{zhang2025cognitioncapturer} & .1750 & .3660 & .7600 & .6100 & .7210 & .7440 & .5770 \\
ViEEG~\citep{liu2026vieeg} & -- & .3560 & .7870 & .8810 & .7480 & .7980 & .5840 \\
AVDE~\citep{dai2026avde} & .1880 & \underline{.3960} & .8170 & .8890 & .7650 & .7950 & .5570 \\
Brain-HIVE~\citep{zheng2026hierarchical} & \underline{.2190} & .3560 & \underline{.8760} & \underline{.9260} & \underline{.7880} & \underline{.8270} & \underline{.5310} \\
\midrule
\textbf{\method} & \textbf{.2907} & \textbf{.3994} & \textbf{.9430} & \textbf{.9697} & \textbf{.8636} & \textbf{.8426} & \textbf{.4625} \\
\bottomrule
\end{tabular}%
}
\end{table}

\begin{table}[H]
\centering
\caption{\textbf{Ten-subject average reconstruction comparison.} Values averaged across Sub-01
through Sub-10. ATM averages are computed from the per-subject values reported in
AVDE~\citep{dai2026avde}, Table 14(a). Higher is better except SwAV ($\downarrow$).}
\label{tab:recon_avg_all}
\resizebox{\columnwidth}{!}{%
\begin{tabular}{lccccccc}
\toprule
Method & PixCorr & SSIM & Alex(2) & Alex(5) & Inc. & CLIP & SwAV$\downarrow$ \\
\midrule
ATM~\citep{li2024visual} & .130 & .339 & .740 & .822 & .685 & .716 & .599 \\
CognitionCapturer~\citep{zhang2025cognitioncapturer} & .143 & .347 & .754 & .623 & .669 & .715 & .590 \\
AVDE~\citep{dai2026avde} & .147 & \underline{.366} & .766 & .835 & .724 & .747 & .587 \\
Brain-HIVE~\citep{zheng2026hierarchical} & \underline{.195} & .336 & \underline{.843} & \underline{.905} & \underline{.756} & \textbf{.808} & \underline{.554} \\
\midrule
\textbf{\method} & \textbf{.237} & \textbf{.368} & \textbf{.910} & \textbf{.945} & \textbf{.816} & \underline{.798} & \textbf{.488} \\
\bottomrule
\end{tabular}%
}
\end{table}

Table~\ref{tab:recon_avg_all} summarizes the ten-subject average for each method. \method improves
PixCorr, SSIM, AlexNet(2), AlexNet(5), Inception, and SwAV compared to all four baselines. For
CLIP, \method is below Brain-HIVE (0.798 vs 0.808) but above AVDE (0.747), ATM (0.716), and
CognitionCapturer (0.715).

At the per-subject level, \method improves PixCorr, SSIM, AlexNet(2), AlexNet(5), Inception, and
SwAV for all ten subjects compared to Brain-HIVE; CLIP improves on three subjects. Against AVDE,
\method improves PixCorr, AlexNet(2), AlexNet(5), Inception, CLIP, and SwAV for all ten subjects,
and improves SSIM on six. Compared to ATM and CognitionCapturer, \method improves every metric on
all subjects except SSIM, where it improves on eight of ten subjects for each baseline.

\begin{table}[H]
\centering
\caption{\textbf{\method} Reconstruction on THINGS-EEG All Subjects.}
\label{tab:recon_ours_all}
\resizebox{\columnwidth}{!}{%
\begin{tabular}{lccccccc}
\toprule
Subject & PixCorr & SSIM & Alex(2) & Alex(5) & Inc. & CLIP & SwAV$\downarrow$ \\
\midrule

Sub-01 & .2289 & .3869 & .9169 & .9377 & .8012 & .7667 & .5099 \\
Sub-02 & .2309 & .3722 & .9104 & .9452 & .8073 & .7947 & .4943 \\
Sub-03 & .2257 & .3532 & .9000 & .9364 & .8039 & .7913 & .4982 \\
Sub-04 & .2064 & .3684 & .8882 & .9388 & .8273 & .8080 & .4934 \\
Sub-05 & .2077 & .3338 & .8824 & .9311 & .7689 & .7615 & .5139 \\
Sub-06 & .2515 & .3478 & .9100 & .9464 & .8357 & .8027 & .4810 \\
Sub-07 & .2055 & .3706 & .9088 & .9422 & .8009 & .7879 & .4945 \\
Sub-08 & .2907 & .3994 & .9430 & .9697 & .8636 & .8426 & .4625 \\
Sub-09 & .2583 & .3670 & .9062 & .9411 & .8118 & .7835 & .4808 \\
Sub-10 & .2607 & .3838 & .9296 & .9623 & .8394 & .8425 & .4562 \\

\bottomrule
\end{tabular}%
}
\end{table}

\begin{table}[H]
\centering
\caption{\textbf{Brain-HIVE}~\citep{zheng2026hierarchical} Reconstruction on THINGS-EEG All Subjects.}
\label{tab:recon_hierarchical_all}
\resizebox{\columnwidth}{!}{%
\begin{tabular}{lccccccc}
\toprule
Subject & PixCorr & SSIM & Alex(2) & Alex(5) & Inc. & CLIP & SwAV$\downarrow$ \\
\midrule

Sub-01 & .1930 & .3320 & .8350 & .8830 & .7270 & .7570 & .5780 \\
Sub-02 & .1880 & .3410 & .8460 & .9010 & .7690 & .8070 & .5590 \\
Sub-03 & .1960 & .3240 & .8340 & .9000 & .7550 & .8260 & .5660 \\
Sub-04 & .1870 & .3200 & .8210 & .9030 & .7740 & .8240 & .5530 \\
Sub-05 & .1790 & .3170 & .8310 & .8930 & .7050 & .7970 & .5650 \\
Sub-06 & .2110 & .3290 & .8520 & .9200 & .7580 & .8110 & .5610 \\
Sub-07 & .1790 & .3360 & .8330 & .9140 & .7540 & .8050 & .5540 \\
Sub-08 & .2190 & .3560 & .8760 & .9260 & .7880 & .8270 & .5310 \\
Sub-09 & .1980 & .3420 & .8420 & .8890 & .7570 & .7830 & .5460 \\
Sub-10 & .2030 & .3580 & .8580 & .9220 & .7770 & .8460 & .5300 \\

\bottomrule
\end{tabular}%
}
\end{table}

\begin{table}[H]
\centering
\caption{\textbf{AVDE}~\citep{dai2026avde} Reconstruction on THINGS-EEG All Subjects.}
\label{tab:recon_avde_all}
\resizebox{\columnwidth}{!}{%
\begin{tabular}{lccccccc}
\toprule
Subject & PixCorr & SSIM & Alex(2) & Alex(5) & Inc. & CLIP & SwAV$\downarrow$ \\
\midrule

Sub-01 & .1380 & .3620 & .7500 & .8370 & .7250 & .7210 & .6090 \\
Sub-02 & .1200 & .3880 & .7540 & .8110 & .7100 & .7370 & .6040 \\
Sub-03 & .1680 & .3790 & .7630 & .8270 & .7040 & .7460 & .6030 \\
Sub-04 & .1260 & .3610 & .7480 & .8350 & .7310 & .7650 & .5930 \\
Sub-05 & .1450 & .3730 & .7430 & .8140 & .6910 & .7320 & .5860 \\
Sub-06 & .1280 & .3640 & .7680 & .8320 & .7070 & .7170 & .5840 \\
Sub-07 & .1260 & .3510 & .7600 & .8270 & .7330 & .7310 & .5880 \\
Sub-08 & .1880 & .3960 & .8170 & .8890 & .7650 & .7950 & .5570 \\
Sub-09 & .1560 & .3390 & .7530 & .8100 & .7130 & .7260 & .6000 \\
Sub-10 & .1730 & .3490 & .8070 & .8710 & .7640 & .8000 & .5430 \\

\bottomrule
\end{tabular}%
}
\end{table}

\begin{table}[H]
\centering
\caption{\textbf{ATM}~\citep{li2024visual} Reconstruction on THINGS-EEG All Subjects.
Values are taken from Table 14(a) of AVDE~\citep{dai2026avde}.}
\label{tab:recon_atm_all}
\resizebox{\columnwidth}{!}{%
\begin{tabular}{lccccccc}
\toprule
Subject & PixCorr & SSIM & Alex(2) & Alex(5) & Inc. & CLIP & SwAV$\downarrow$ \\
\midrule

Sub-01 & .1360 & .3540 & .7200 & .8310 & .7100 & .7280 & .5890 \\
Sub-02 & .1080 & .3010 & .6880 & .7750 & .6570 & .7050 & .6180 \\
Sub-03 & .1450 & .3400 & .7470 & .8580 & .7510 & .7590 & .5900 \\
Sub-04 & .0750 & .3050 & .7290 & .7820 & .6940 & .6880 & .6230 \\
Sub-05 & .1330 & .3520 & .7380 & .7910 & .6370 & .7070 & .6120 \\
Sub-06 & .1400 & .3630 & .7530 & .8340 & .6860 & .7420 & .5950 \\
Sub-07 & .1550 & .3600 & .7690 & .8510 & .6840 & .6970 & .6080 \\
Sub-08 & .1630 & .3450 & .7860 & .8680 & .7300 & .7700 & .5750 \\
Sub-09 & .1340 & .3380 & .7360 & .7880 & .6260 & .6520 & .6060 \\
Sub-10 & .1120 & .3290 & .7350 & .8430 & .6740 & .7080 & .5700 \\

\bottomrule
\end{tabular}%
}
\end{table}

\begin{table}[H]
\centering
\caption{\textbf{CognitionCapturer}~\citep{zhang2025cognitioncapturer} Reconstruction on THINGS-EEG All Subjects.}
\label{tab:recon_cc_all}
\resizebox{\columnwidth}{!}{%
\begin{tabular}{lccccccc}
\toprule
Subject & PixCorr & SSIM & Alex(2) & Alex(5) & Inc. & CLIP & SwAV$\downarrow$ \\
\midrule

Sub-01 & .1480 & .3340 & .7410 & .6260 & .6660 & .7110 & .5920 \\
Sub-02 & .1470 & .3440 & .7640 & .6180 & .6610 & .7250 & .5900 \\
Sub-03 & .1400 & .3070 & .7150 & .5490 & .6900 & .7100 & .6030 \\
Sub-04 & .1260 & .3550 & .8010 & .6600 & .7010 & .7650 & .5430 \\
Sub-05 & .1300 & .3430 & .7310 & .6390 & .5940 & .6550 & .6110 \\
Sub-06 & .1220 & .3370 & .7480 & .6200 & .6460 & .6880 & .6300 \\
Sub-07 & .1450 & .3550 & .7770 & .6230 & .7310 & .7210 & .5760 \\
Sub-08 & .1750 & .3660 & .7600 & .6100 & .7210 & .7440 & .5770 \\
Sub-09 & .1480 & .3370 & .7310 & .6230 & .6250 & .6920 & .6050 \\
Sub-10 & .1520 & .3890 & .7730 & .6640 & .6570 & .7360 & .5690 \\

\bottomrule
\end{tabular}%
}
\end{table}

\begin{figure}[H]
  \centering
  \includegraphics[width=\textwidth]{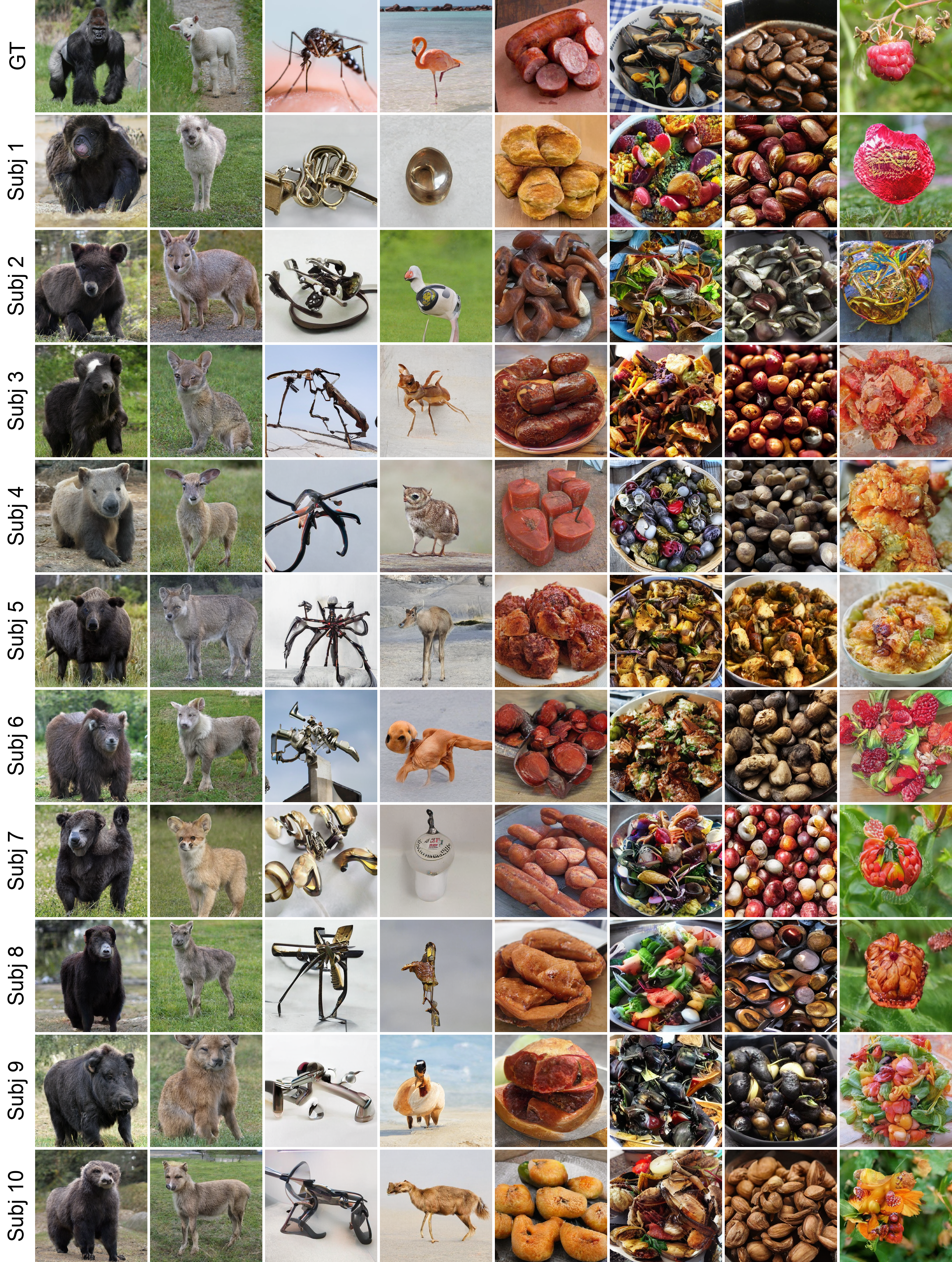}
  \caption{\textbf{All-subject reconstruction showcase (1/2).} The top row shows the
  ground-truth (GT) images; the remaining rows show \method reconstructions for Subjects 1--10.
  Each column corresponds to the same test image across subjects.}
  \label{fig:sample_showcase_1}
\end{figure}

\begin{figure}[H]
  \centering
  \includegraphics[width=\textwidth]{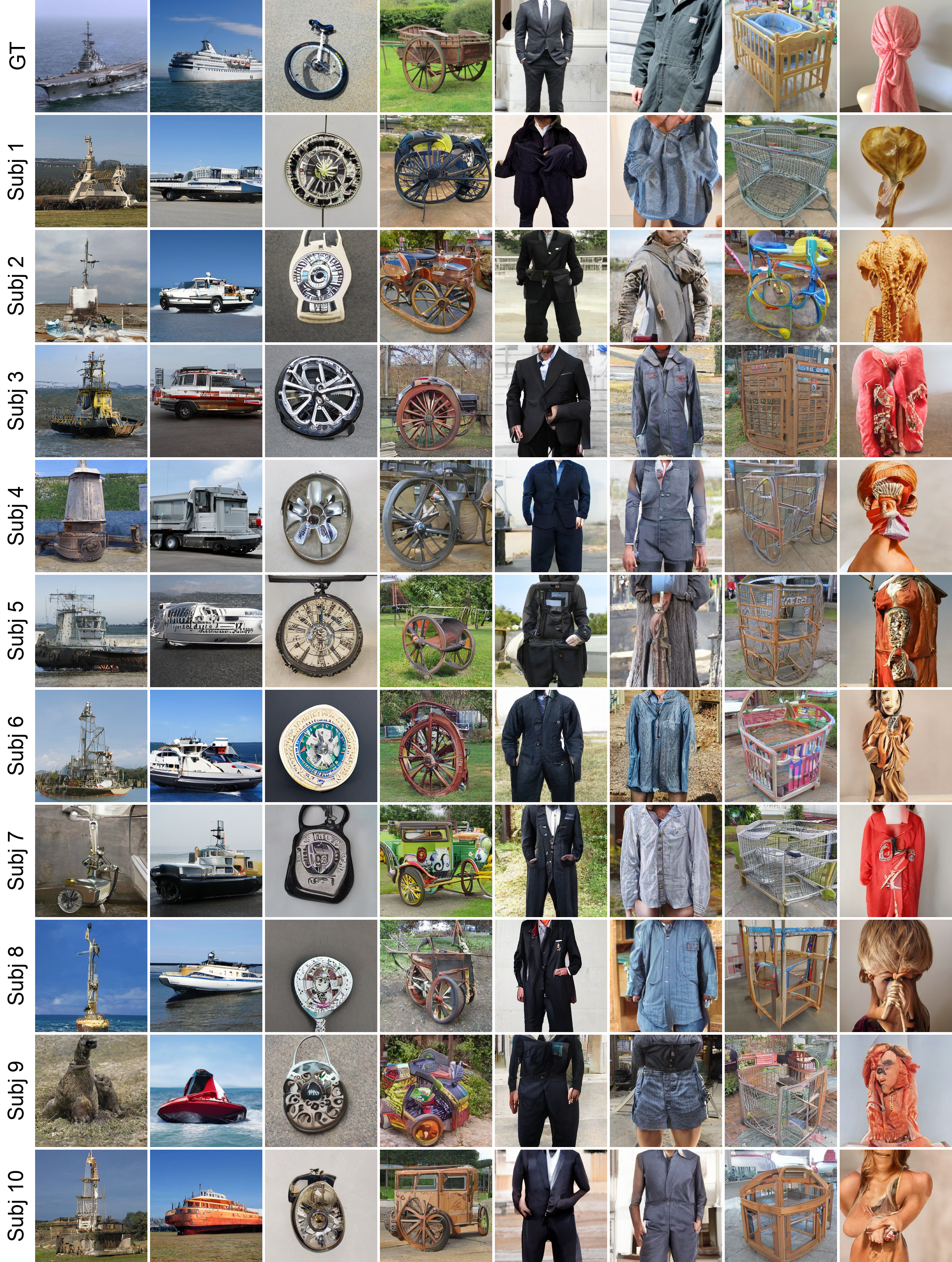}
  \caption{\textbf{All-subject reconstruction showcase (2/2).} Eight additional test images
  are shown in the same layout as Figure~\ref{fig:sample_showcase_1}: ground truth (GT) in
  the top row, followed by \method reconstructions for Subjects 1--10.}
  \label{fig:sample_showcase_2}
\end{figure}

\clearpage
\paragraph{Qualitative reconstructions across subjects.}
Figures~\ref{fig:sample_showcase_1} and~\ref{fig:sample_showcase_2} show selected test examples
for all ten subjects. Each column pairs a ground-truth image with the corresponding
subject-specific reconstructions.

\clearpage
\clearpage

\subsection{Cross-Paper Qualitative Comparison with AVDE}
\label{app:avde_qualitative}

\begin{figure*}[t]
  \centering
  \includegraphics[width=\textwidth]{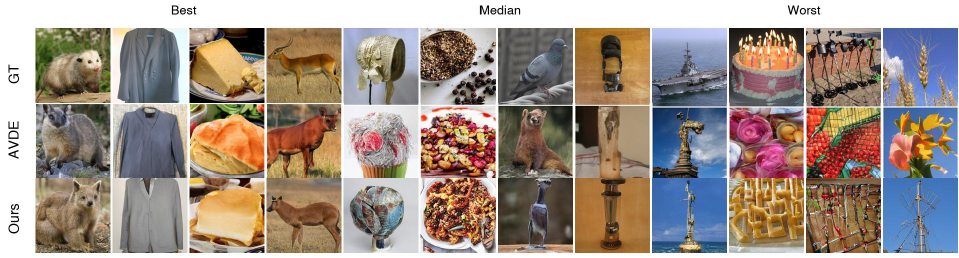}
  \caption{\textbf{Cross-paper qualitative comparison on Subject 8.} Columns are grouped
  by the quality categories reported in AVDE (Best, Median, and Worst); rows show the
  ground truth (GT), AVDE, and \method reconstructions.}
  \label{fig:avde_ours_selected}
\end{figure*}

For an additional visual reference, Figure~\ref{fig:avde_ours_selected} compares our
reconstructions with the Subject-8 examples reported by AVDE. The same ground-truth
stimuli are used in each column; the AVDE examples are reproduced from its published
Figure~7, with four examples selected from each reported quality group.

\subsection{Encoder Comparisons and Capacity Controls}
\label{app:encoder_controls}

\paragraph{Comparison encoder structures.}
In Eq.~\ref{eq:eegproject}, $b_1,b_2\in\mathbb{R}^{D}$, and LayerNorm has learned
scale and bias. For the deployed widths $D_H=1024$ and $D_L=1536$, the two EEGProject
encoders contain $\sum_{D\in\{1024,1536\}}(4250D+D^2+4D)=14{,}298{,}112$
trainable parameters. Parameter counts in Table~\ref{tab:linear_comparison} include all
trainable parameters of both EEG encoders, including biases and, for EEGProject, LayerNorm,
but exclude the alignment projectors. The corresponding Linear count is
$\sum_{D\in\{1024,1536\}}(4250D+D)=10{,}882{,}560$.

The controlled comparison uses the following implementations. Linear flattens the EEG input and
applies a single affine projection, without a nonlinearity, normalization, or residual block.
All encoder comparisons use the fixed Stage-1 training protocol described in
Appendix~\ref{app:implementation_details}.
TSConv applies temporal
convolution followed by average pooling and spatial convolution; its reference configuration
uses a pooling window of $W=51$ samples and stride $S=5$, corresponding to a 204-ms smoothing
window and a 20-ms output grid. ATM places an iTransformer and convolutional patch embedding
before a projection head with the same linear--residual--normalization form as EEGProject
(dropout 0.5 rather than 0.3). LaBraM uses the pretrained LaBraM Transformer encoder; its
input path resamples the EEG to 200 Hz, uses a single patch over the 1-s temporal window, and
applies stride-8 temporal convolutions before the Transformer. These structural details are
reported here for completeness; the main text focuses on the controlled performance and
temporal analyses. All LaBraM results reported in the paper use this pretrained initialization.
\rev{The LaBraM backbone is loaded from the pretrained checkpoint and fully fine-tuned (not frozen)
with learning rate $10^{-4}$; inputs are resampled to 200~Hz with one 200-sample patch per channel,
and only the readout head and its final normalization layer are newly initialized.}

\paragraph{ATM matched-head comparison.}
ATM and EEGProject use the same form of EEG readout head; ATM additionally places an iTransformer
and convolutional patch embedding before it, while its readout dropout is 0.5 rather than 0.3.
The complete reconstruction comparison appears in Table~\ref{tab:encoder_comparison} and uses the
fixed Stage-1 checkpoints followed by the common Stage-2 protocol at epoch 150. ATM is
lower on every retained reconstruction metric.

The retrieval comparison uses five seeds for each encoder. High-level Top-1 is effectively tied,
whereas ATM has lower low-level retrieval and lower overall retrieval accuracy.

For temporal attribution, 25.8\%/29.0\% of EEGProject's positive high-/low-level contribution and
26.2\%/31.0\% of ATM's fall in the 60--160 ms interval. ATM therefore preserves a similar broad
early-time profile despite its low-level performance loss. Its attention matrix, averaged over
200 examples and four heads, has normalized entropy 0.9843, mean off-diagonal weight 0.0548
(uniform baseline: $1/18=0.0556$), and mean per-element $L_1$ distance 0.0063 from the uniform
matrix. Excluding interactions with the subject token, most off-diagonal entries lie between
0.057 and 0.061. These statistics establish that the learned channel attention is nearly uniform.
\rev{Per-example statistics, uniform-attention replacement, and a z-score control
(Appendix~\ref{app:atm_attention}) show that this near-uniformity is not caused by MVNN.}

\paragraph{Linear capacity control.}
Table~\ref{tab:linear_comparison} compares EEGProject with its purely linear counterpart under the
same five-seed Stage-1 protocol. Linear remains close to EEGProject on
both branches and overall retrieval accuracy despite removing the residual nonlinear block. This lower-bound
control complements the width sweep without establishing that capacity has no effect.

\begin{table}[h!]
\centering
\caption{\textbf{Linear capacity control on Subject 8.} Mean $\pm$ standard deviation over five
Stage-1 seeds using the fixed branch-specific epochs described in Appendix~\ref{app:encoder_controls}.}
\label{tab:linear_comparison}
\resizebox{\columnwidth}{!}{%
\begin{tabular}{lccccc}
\toprule
Encoder & Parameters (M) & High Top-1 & Low Top-1 & Fusion Top-1 & Fusion Top-5 \\
\midrule
Linear & 10.88 & $73.60\pm2.22$ & $76.60\pm1.75$ & $82.60\pm2.43$ & $99.00\pm0.35$ \\
EEGProject & 14.30 & $71.20\pm2.05$ & $77.60\pm1.52$ & $84.20\pm0.91$ & $98.40\pm0.42$ \\
\bottomrule
\end{tabular}%
}
\end{table}

\paragraph{EEGProject width sweep.}
Table~\ref{tab:eegproject_width_sweep} gives the retrieval accuracies summarized in
Figure~\ref{fig:encoder_triptych}a. The sweep varies the hidden width of the EEGProjectWidth
variant. Its $D=1024$ entry has 13.433M parameters and does not represent the deployed
14.30M model in Table~\ref{tab:linear_comparison}, whose branch widths are $D_H=1024$
and $D_L=1536$ (Eq.~\ref{eq:eegproject}). Each width is evaluated in one run with seed 2025;
these entries are not five-seed means. Increasing hidden width over the 110-fold parameter
range does not yield a monotonic improvement in either Top-1 or Top-5. This exploratory
sweep does not establish an optimal width or a statistically reliable ordering among widths.

\begin{table}[h!]
\centering
\caption{\textbf{EEGProject capacity sweep on Subject 8.} One run per width (seed 2025);
retrieval reports 200-way Top-1/Top-5 accuracy (\%).}
\label{tab:eegproject_width_sweep}
\begin{tabular}{rrrr}
\toprule
Hidden width & Parameters (M) & Top-1 & Top-5 \\
\midrule
64   & 0.719 & 82.5 & \textbf{98.0} \\
128  & 1.452 & \textbf{84.0} & 97.0 \\
256  & 2.967 & \textbf{84.0} & 97.5 \\
512  & 6.194 & 83.0 & 96.5 \\
1024 & 13.433 & 81.5 & 97.0 \\
2048 & 31.058 & 82.5 & 97.0 \\
4096 & 78.892 & 81.0 & 96.5 \\
\bottomrule
\end{tabular}
\end{table}

\subsection{Temporal Generalization, Attribution, and Intervention Protocols}
\label{app:temporal_analysis}

\paragraph{Temporal-generalization and signed attribution.}
For temporal generalization, we independently train a Stage-1 EEG--image alignment model at each
temporal location and evaluate it at every other location on a 16-ms grid from 0 to 352 ms. We use
$\mathrm{win}=1$, so the input at each location contains a single sample from the 17 selected
channels and has shape $[B,17,1]$, with no within-window temporal axis or relative temporal
position. The high-level and low-level branches align the EEG representation with the RN50
high-level and RN50-LOW image features, respectively. Each branch uses a symmetric EEG--image
InfoNCE objective with the image-only L2 normalization and fixed logit scale specified in
Appendix~\ref{app:implementation_details}.
The positive label for each EEG sample is its paired image within the batch, while the other
in-batch images are negatives. Evaluation uses 200-way image-retrieval Top-1 accuracy. The
main-text matrices report the high- and low-level targets separately. The signed occlusion curve
in Figure~\ref{fig:encoder_triptych}b spans the 0--1000 ms input window and serves as a model-level
diagnostic: an 8-ms EEG window is masked at 4-ms steps and the difference between the original and
masked matched EEG--image scores is averaged over 200 tests. Negative values are not interpreted as
a reversed neural code.

\paragraph{Complete retrieval and reconstruction interventions.}
Table~\ref{tab:temporal_interventions} pairs Stage-1 retrieval with the associated Stage-2
reconstruction results for the configurations summarized in Figure~\ref{fig:encoder_triptych}c.
For EEGProject, we introduce two TSConv-inspired controls. First-layer weights are shared within
40-ms blocks, so all samples in a block enter the linear readout through their aggregate response;
this simulates non-overlapping temporal aggregation without resampling the stored input. The second
control applies a $W=51$ overlapping average to the input while retaining a dense 4-ms grid,
matching TSConv's 204-ms pooling extent but not its stride. We evaluate a $2\times2$ factorial design over
pooling window $W$ and stride $S$. These operations vary two architectural aspects of the same
effective temporal-granularity axis: aggregation extent and output-grid density. Every reconstruction
row in Table~\ref{tab:temporal_interventions} uses the same Stage-2 setup: the corresponding fixed
Stage-1 checkpoints initialize the branches, the EEG encoder remains unfrozen with a $0.1\times$
learning-rate scale, the VAR decoder is trained for 150 epochs, and the visual encoder and VQ
tokenizer remain frozen. All reconstruction metrics are evaluated at epoch 150. Both EEGProject coarsening
controls degrade all seven reconstruction metrics. For TSConv, reducing either the pooling window or
the stride improves mean retrieval accuracy. Stride refinement improves all seven reconstruction metrics,
whereas window reduction alone improves five. Combining both refinements improves all seven metrics over
the original TSConv and brings its retrieval and reconstruction performance close to EEGProject.
In Table~\ref{tab:temporal_interventions}, ``Smoothing'' denotes an explicit input or pooling
operation, while ``Weight grid'' denotes the interval between positions exposed to distinct
downstream weights; the block-aggregation effect of EEGProject weight sharing is described above.

\begin{table*}[h!]
\centering
\caption{\textbf{Bidirectional temporal interventions on Subject 8.} Retrieval reports the
mean $\pm$ std over the same five fixed seeds of 200-way Top-1/Top-5 accuracy (\%); reconstruction is evaluated at
epoch 150. Higher is better except SwAV ($\downarrow$).}
\label{tab:temporal_interventions}
\resizebox{\textwidth}{!}{%
\begin{tabular}{lcc|cc|ccccccc}
\toprule
& \multicolumn{2}{c|}{Temporal setup} & \multicolumn{2}{c|}{Retrieval} & \multicolumn{7}{c}{Reconstruction} \\
\cmidrule(lr){2-3}\cmidrule(lr){4-5}\cmidrule(lr){6-12}
Encoder & Smoothing & Weight grid & Top-1 & Top-5 & PixCorr & SSIM & Alex(2) & Alex(5) & Inc. & CLIP & SwAV$\downarrow$ \\
\midrule
EEGProject & None & 4 ms & $84.20\pm0.91$ & $98.40\pm0.42$ & .2907 & .3994 & .9430 & .9697 & .8636 & .8426 & .4625 \\
EEGProject & None & 40 ms & $72.30\pm2.17$ & $95.70\pm1.04$ & .2077 & .3748 & .8851 & .9422 & .8353 & .8136 & .4843 \\
EEGProject & 204 ms & 4 ms & $71.30\pm3.05$ & $97.00\pm0.71$ & .1703 & .3770 & .8314 & .9069 & .7995 & .7830 & .5040 \\
\midrule
TSConv & 204 ms & 20 ms & $79.30\pm1.68$ & $96.20\pm0.57$ & .2275 & .3754 & .9077 & .9527 & .8218 & .8090 & .4874 \\
TSConv & 204 ms & 4 ms & $81.90\pm2.33$ & $97.70\pm0.45$ & .2408 & .3904 & .9196 & .9540 & .8320 & .8339 & .4751 \\
TSConv & 20 ms & 20 ms & $82.50\pm1.00$ & $98.00\pm0.94$ & .2188 & .3943 & .9147 & .9530 & .8363 & .8107 & .4888 \\
TSConv & 20 ms & 4 ms & $84.60\pm1.39$ & $98.70\pm0.84$ & .2691 & .4086 & .9387 & .9668 & .8590 & .8409 & .4618 \\
\bottomrule
\end{tabular}%
}
\end{table*}

The full EEGProject weight-sharing sweep progressively enlarges the non-overlapping blocks over
which first-layer weights are tied. Because all samples within a block share the same coefficient,
the readout depends on their blockwise aggregate. Top-1/Top-5 retrieval is stable through
20 ms, decreases sharply at 40 ms, and collapses at 100--200 ms
(Table~\ref{tab:eegproject_weight_sharing}).

\begin{table}[t]
\centering
\caption{\textbf{EEGProject temporal weight-sharing sweep on Subject 8.} The block length is the
smallest interval over which first-layer weights are forced to be identical. 200-way Top-1/Top-5 retrieval accuracy (\%) is reported as mean $\pm$ std over the same five fixed seeds as Table~\ref{tab:temporal_interventions}.}
\label{tab:eegproject_weight_sharing}
\begin{tabular}{lccccc}
\toprule
Metric & 4 ms & 20 ms & 40 ms & 100 ms & 200 ms \\
\midrule
Top-1 & $84.20\pm0.91$ & $83.80\pm1.35$ & $72.30\pm2.17$ & $48.10\pm2.04$ & $27.70\pm1.60$ \\
Top-5 & $98.40\pm0.42$ & $98.70\pm0.76$ & $95.70\pm1.04$ & $82.10\pm1.08$ & $59.60\pm1.43$ \\
\bottomrule
\end{tabular}
\end{table}

For compact visualization only, Figure~\ref{fig:encoder_triptych}c summarizes reconstruction with
an index relative to the controlled EEGProject reference $r$:
\begin{equation}
I(x)=100\exp\!\left[\frac{1}{7}\left(
\sum_{m\in\mathcal M_{+}}\log\frac{m(x)}{m(r)}+
\log\frac{\operatorname{SwAV}(r)}{\operatorname{SwAV}(x)}
\right)\right],
\end{equation}
where $\mathcal M_{+}$ contains PixCorr, SSIM, AlexNet(2), AlexNet(5), InceptionV3, and
CLIP~\citep{radford2021clip}; SwAV follows~\citet{caron2020swav}.
This geometric mean gives equal multiplicative weight to the six higher-is-better metrics and the
inverted SwAV ratio. It is not introduced as an additional evaluation metric; all claims are based
on the individual values in Table~\ref{tab:temporal_interventions}.
\FloatBarrier

\subsection{Cross-Subject Replication on Subjects 5 and 9}
\label{app:cross_subject_interventions}

To check that the encoder ranking of Table~\ref{tab:encoder_comparison} and the bidirectional
interventions of Table~\ref{tab:temporal_interventions} do not depend on Subject 8, we repeat both
on Subjects 5 and 9 under the same Stage-1 and Stage-2 protocols: retrieval is averaged over five
seeds, and reconstruction is one Stage-2 run per configuration evaluated at epoch 150.
Table~\ref{tab:encoder_comparison_s5s9} reports the encoder comparison. EEGProject gives the
highest Top-1 and Top-5 and the best PixCorr, AlexNet(2), AlexNet(5), Inception, and SwAV on both
subjects; ATM is higher on SSIM and CLIP on Subject 5 and on CLIP on Subject 9, TSConv has the
highest SSIM on Subject 9, and LaBraM remains far weakest.
Table~\ref{tab:temporal_interventions_s5s9} reports the two endpoint interventions. Sharing
EEGProject's first-layer weights within 40-ms blocks lowers Top-1 by 15.8 and 18.2 points on
Subjects 5 and 9 and degrades six and seven of the seven reconstruction metrics, respectively; the
exception is SSIM on Subject 5, consistent with the SSIM diagnostic in
Appendix~\ref{app:recon_diagnostics}. Reducing TSConv's pooling window to 20~ms and its stride to
4~ms raises Top-1 by 5.5 and 4.4 points and improves seven and six of the seven metrics; the
exception is SSIM on Subject 9. Both intervention directions therefore reproduce the Subject-8
pattern.

\begin{table*}[h!]
\centering
\caption{\textbf{Controlled encoder comparison on Subjects 5 and 9.} Same protocol as
Table~\ref{tab:encoder_comparison}: retrieval reports 200-way Top-1/Top-5 accuracy (\%) averaged
over five seeds, and reconstruction uses one Stage-2 run per configuration at epoch 150. Higher is
better except SwAV ($\downarrow$); best per subject and column in \textbf{bold}.}
\label{tab:encoder_comparison_s5s9}
\resizebox{\textwidth}{!}{%
\begin{tabular}{llcc|ccccccc}
\toprule
Subject & Encoder & Top-1 & Top-5 & PixCorr & SSIM & Alex(2) & Alex(5) & Inc. & CLIP & SwAV$\downarrow$ \\
\midrule
\multirow{4}{*}{Sub-05} & EEGProject & \textbf{65.90} & \textbf{90.30} & \textbf{.2077} & .3338 & \textbf{.8824} & \textbf{.9311} & \textbf{.7689} & .7615 & \textbf{.5139} \\
 & ATM & 63.80 & 85.40 & .2018 & \textbf{.3674} & .8635 & .9084 & .7666 & \textbf{.7661} & .5221 \\
 & TSConv & 56.40 & 83.70 & .1879 & .3488 & .8427 & .8929 & .7014 & .7447 & .5375 \\
 & LaBraM & 11.90 & 26.80 & .0564 & .2493 & .5038 & .5084 & .4950 & .5081 & .7259 \\
\midrule
\multirow{4}{*}{Sub-09} & EEGProject & \textbf{75.00} & \textbf{96.70} & \textbf{.2583} & .3670 & \textbf{.9062} & \textbf{.9411} & \textbf{.8118} & .7835 & \textbf{.4808} \\
 & ATM & 74.20 & 95.70 & .2398 & .3828 & .8994 & .9377 & .7957 & \textbf{.7849} & .4990 \\
 & TSConv & 64.80 & 92.10 & .2251 & \textbf{.3855} & .8621 & .9067 & .7573 & .7698 & .5082 \\
 & LaBraM & 20.20 & 42.80 & .0711 & .2886 & .5245 & .5218 & .4882 & .5067 & .7145 \\
\bottomrule
\end{tabular}%
}
\end{table*}

\begin{table*}[h!]
\centering
\caption{\textbf{Bidirectional temporal interventions on Subjects 5 and 9.} Rows are the reference
and endpoint configurations of Table~\ref{tab:temporal_interventions}. Retrieval reports 200-way
Top-1/Top-5 accuracy (\%) averaged over five seeds; reference rows repeat the corresponding entries
of Table~\ref{tab:encoder_comparison_s5s9}. Reconstruction is one Stage-2 run per configuration at
epoch 150. Higher is better except SwAV ($\downarrow$).}
\label{tab:temporal_interventions_s5s9}
\resizebox{\textwidth}{!}{%
\begin{tabular}{llcc|cc|ccccccc}
\toprule
& & \multicolumn{2}{c|}{Temporal setup} & \multicolumn{2}{c|}{Retrieval} & \multicolumn{7}{c}{Reconstruction} \\
\cmidrule(lr){3-4}\cmidrule(lr){5-6}\cmidrule(lr){7-13}
Subject & Encoder & Smoothing & Weight grid & Top-1 & Top-5 & PixCorr & SSIM & Alex(2) & Alex(5) & Inc. & CLIP & SwAV$\downarrow$ \\
\midrule
\multirow{4}{*}{Sub-05} & EEGProject & None & 4 ms & 65.90 & 90.30 & .2077 & .3338 & .8824 & .9311 & .7689 & .7615 & .5139 \\
 & EEGProject & None & 40 ms & 50.10 & 79.60 & .1582 & .3385 & .7892 & .8506 & .6861 & .7320 & .5447 \\
 & TSConv & 204 ms & 20 ms & 56.40 & 83.70 & .1879 & .3488 & .8427 & .8929 & .7014 & .7447 & .5375 \\
 & TSConv & 20 ms & 4 ms & 61.90 & 91.20 & .1972 & .3712 & .8835 & .9192 & .7361 & .7670 & .5144 \\
\midrule
\multirow{4}{*}{Sub-09} & EEGProject & None & 4 ms & 75.00 & 96.70 & .2583 & .3670 & .9062 & .9411 & .8118 & .7835 & .4808 \\
 & EEGProject & None & 40 ms & 56.80 & 89.50 & .1542 & .3578 & .8404 & .9015 & .7735 & .7760 & .5087 \\
 & TSConv & 204 ms & 20 ms & 64.80 & 92.10 & .2251 & .3855 & .8621 & .9067 & .7573 & .7698 & .5082 \\
 & TSConv & 20 ms & 4 ms & 69.20 & 94.70 & .2509 & .3788 & .8978 & .9332 & .7967 & .8003 & .4866 \\
\bottomrule
\end{tabular}%
}
\end{table*}

\subsection{Alignment and Augmentation Controls}
\label{app:alignment_ablations}
We report branch-wise retrieval and additional controls for the visual alignment targets.

\paragraph{Branch-wise retrieval.}
Table~\ref{tab:alignment_branch_retrieval} reports the complete five-seed results summarized in
Sec.~\ref{sec:result_alignment}.

\begin{table}[t]
\centering
\caption{\textbf{Branch-wise retrieval on Subject 8.} Mean $\pm$ std over five Stage-1 seeds.}
\label{tab:alignment_branch_retrieval}
\begin{tabular}{lccc}
\toprule
& High & Low & Fusion \\
\midrule
Top-1 (\%) & $71.20\pm2.05$ & $77.60\pm1.52$ & $84.20\pm0.91$ \\
Top-5 (\%) & $93.80\pm0.84$ & $97.70\pm0.97$ & $98.40\pm0.42$ \\
\bottomrule
\end{tabular}
\end{table}

We categorized the applied image augmentations into two tiers:
\begin{itemize}
    \item \textbf{High-level:} Gaussian blur, Gaussian noise, low resolution, and mosaic. Inspired by \cite{zhang2026neurobridge}, these choices aim to capture \rev{global configuration} such as subject position, general shape, and color tone.
    \item \textbf{Low-level:} Gabor max response, gradient X, local binary patterns (LBP) texture, and patch shuffling. These are designed to model fine-grained details, including edges, textures, and patterns.
\end{itemize}

For the high-level targets, Gaussian blur uses a $15\times15$ kernel with OpenCV's
automatically determined sigma, and Gaussian noise has mean $0$ and standard deviation $25$
on the $[0,255]$ pixel scale. Low-resolution augmentation downsamples each image to $10\%$
of its original size and restores it with bilinear interpolation. Mosaic downsamples by a
factor of $5$ and restores the image with nearest-neighbor interpolation. Blur and noise
parameters use zero fluctuation range.

For the low-level targets, Gabor maximum response uses kernel size $31$, $\sigma=4$,
orientations $\{0,\pi/4,\pi/2,3\pi/4\}$, wavelength $10$, aspect ratio $0.5$, and phase $0$.
Gradient X uses a Sobel kernel of size $3$. LBP uses radius $1$, eight sampling points, and
the uniform-pattern encoding. Patch shuffling resizes images to $512\times512$ and permutes
the $16\times16$ grid of $32\times32$ patches.

Each transformation is applied to every image when its feature set is extracted, without
an additional application probability. Noise and patch permutations are sampled once during
offline feature extraction and cached. For each level, the four resulting feature sets are
averaged with equal weights, without an identity transformation. These cached pooled features
are used for both training and test-time retrieval as specified in
Appendix~\ref{app:implementation_details}.

Table~\ref{tab:image_augmentation_ablation} compares the proposed augmentation set with no
augmentation and additional transformations of similar types. The proposed set improves retrieval
and reconstruction over no augmentation; adding more types lowers Top-1 from 84.20\% to 73.50\%
and degrades most reconstruction metrics. The tested benefit therefore saturates at the proposed set.
\rev{The additional set keeps the proposed transformations and adds three to the high-level
targets: coarse average pooling and coarse max pooling (pooling factor $16$), and coarse SLIC
superpixels ($50$ segments, compactness $15$, $\sigma=1$). It adds four to the low-level targets:
a Canny edge map (thresholds $50/150$, followed by one $3\times3$ dilation), a HOG visualization
(nine orientations, $16\times16$ cells, $2\times2$ blocks), bilateral filtering (diameter $9$,
$\sigma_\text{color}=\sigma_\text{space}=75$), and fine SLIC color blocks ($2000$ segments,
compactness $15$, $\sigma=1$). Features are pooled with equal weights over all seven
high-level and all eight low-level transformations.}
\rev{The ``w/o image augmentation'' row removes pooling at both training and test time. To isolate
the test-time contribution, we keep the five trained Subject-8 models fixed and change only the test
gallery: pooled features give 84.20$\pm$0.91/98.40$\pm$0.42\% Top-1/Top-5, whereas untransformed
images give 60.90$\pm$2.56/88.60$\pm$2.16\% (paired Top-1 difference 23.30$\pm$2.14 points).
Matching the feature construction between training and retrieval is therefore part of the method;
NeuroBridge~\citep{zhang2026neurobridge} likewise pools augmented image features.}

The ``w/o multi-level'' control in Table~\ref{tab:component_ablation} retains two independent EEG
branches, both aligned to high-level targets with different augmentation sets\rev{: two
EEGProject encoders of width 1024 (10.81M parameters; 12.91M with the alignment projectors), with
Gaussian blur, Gaussian noise, low resolution, and mosaic for one branch and coarse average
pooling, coarse max pooling, and SLIC superpixels for the other}. Its lower retrieval
and reconstruction scores support the benefit of complementary high/low targets over this
same-level ensemble. This differs from reusing one high-level embedding at both decoder routes
in Table~\ref{tab:injection_consistency}.

\begin{table*}[!htbp]
\centering
\caption{\textbf{Image augmentation controls on Subject 8.} Reconstruction is reported at
epoch 150; retrieval is 200-way Top-1/Top-5 accuracy.}
\label{tab:image_augmentation_ablation}
\resizebox{\textwidth}{!}{%
\begin{tabular}{lccccccc|cc}
\toprule
Configuration & PixCorr & SSIM & Alex(2) & Alex(5) & Inc. & CLIP & SwAV$\downarrow$ & Top-1 & Top-5 \\
\midrule
\textbf{\method} & \textbf{.2907} & .3994 & \textbf{.9430} & \textbf{.9697} & \textbf{.8636} & \textbf{.8426} & .4625 & \textbf{84.20} & \textbf{98.40} \\
w/o image augmentation& .2788 & .3976 & .9251 & .9504 & .8385 & .8259 & .4707 & 76.00 & 96.50 \\
w/ additional image augmentation & .2565 & \textbf{.4034} & .9225 & .9605 & .8556 & .8264 & \textbf{.4613} & 73.50 & 97.00 \\
\bottomrule
\end{tabular}%
}
\end{table*}

\FloatBarrier
\subsection{Visualizing Level-Specific Evidence}
\label{app:eegcam_comparison}

\paragraph{EEG-CAM extraction.}
For \method, CAM uses the live RN50 feature of the displayed image $I$, with the image
encoder's standard preprocessing, rather than the cached augmentation-pooled retrieval target.
Specifically, $z_{I\ast}(I)=P_{I\ast}(f_{I\ast}(I))$ and
$\bar z_{I\ast}(I)=z_{I\ast}(I)/\|z_{I\ast}(I)\|_2$.
We back-propagate $S_{\ast}(I)=z_{E\ast}^{\mathsf T}\bar z_{I\ast}(I)$ through the
frozen RN50 image encoder, treating the EEG embedding as a constant. Image normalization
is part of the differentiated computation; the EEG embedding is not L2-normalized.
Grad-CAM uses layer4 for the high-level branch and layers2 and 3 for the low-level branch.
Each map is formed by gradient-weighted channel aggregation, ReLU, and bilinear upsampling
to the image size. The high-level map is min--max normalized. For the low-level branch,
the two upsampled maps are separately min--max normalized, averaged with equal weights,
and min--max normalized again. The resulting maps are overlaid on the input image.
EEG-CAM introduces no additional training objective.

\begin{figure}[p]
  \centering
  \includegraphics[width=\textwidth,height=0.86\textheight,keepaspectratio]{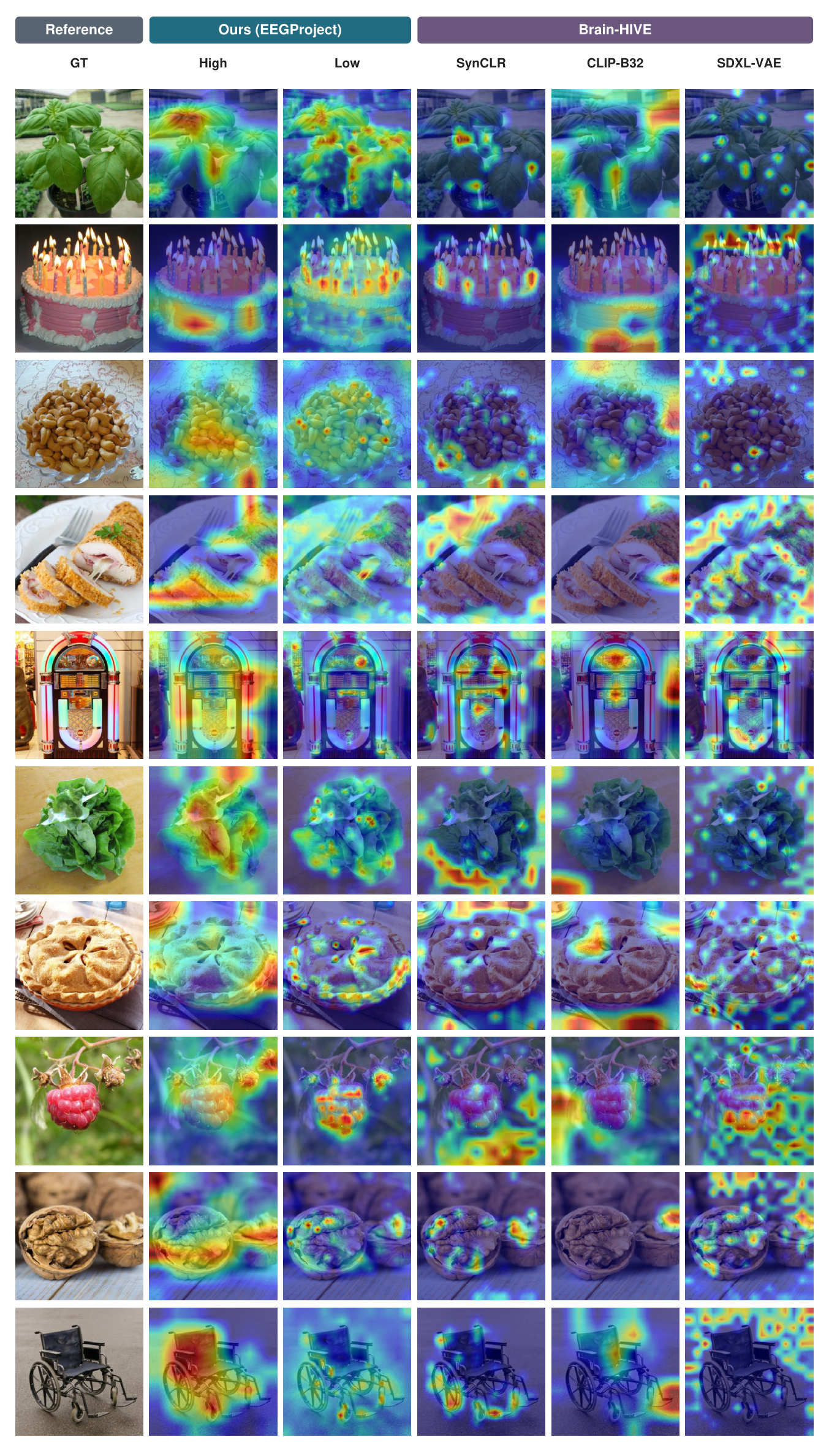}
  \caption{\textbf{EEG-CAM comparison on Subject 8.} Each row shows the same stimulus: ground
  truth, our high- and low-level branches, and Brain-HIVE's SynCLR, CLIP-B32, and SDXL-VAE pathways.
  Our branches show a clearer distinction between broad object-related evidence and local
  texture and edge details in these selected examples.}
  \label{fig:eegcam_comparison}
\end{figure}

\paragraph{Qualitative comparison.}
Previous methods~\citep{zheng2026hierarchical} use different visual models to capture different
levels of visual information, but this does not necessarily yield a clear division between
semantic and structural evidence. Figure~\ref{fig:eegcam_comparison} compares our two branches
with Brain-HIVE's SynCLR, CLIP, and VAE pathways. In these examples, the latter exhibit overlapping
responses or emphasize background regions, making their level-specific roles less clear. This
motivates our use of different feature depths within one visual backbone, paired with
level-specific augmentation sets. Our high-level branch emphasizes broad object-related regions,
while the low-level branch highlights local details such as raspberry surface patterns and
wheelchair components. These visualizations qualitatively \rev{illustrate} a clearer division of
high- and low-level evidence.

\FloatBarrier

\subsection{Training Strategy Ablations}
\label{app:decoder_ablations}

\textbf{Training strategy.} Our final protocol fine-tunes the Stage-1-trained encoders at a 0.1× learning rate during Stage-2 generation training. Table~\ref{tab:training_strategy} compares this with three alternatives. Applying the same learning rate to all modules (``Same LR, encoder unfrozen'') substantially lowers all metrics in this experiment, suggesting that the aligned encoders benefit from gentler adaptation. Freezing the encoders entirely (``Encoder frozen'') also degrades performance, though less severely, indicating that some encoder adaptation is beneficial. Joint training—optimizing both alignment and generation objectives simultaneously—degrades all metrics further (PixCorr drops to .1998, SSIM to .3697); under this setup, the two objectives do not optimize stably together. Together, these results support the two-stage protocol and the 0.1× learning-rate choice for the Stage-1-trained components.

\begin{table}[t]
\centering
\caption{\textbf{Training strategy ablations on Subject 8.} Reconstruction at epoch 150. All rows use the same conditioning configuration (High$\rightarrow$SOS, Low$\rightarrow$AdaLN). ``Same LR'' applies uniform learning rates; ``Encoder frozen'' keeps encoders fixed in Stage 2; ``Joint training'' optimizes alignment and generation losses simultaneously.}
\label{tab:training_strategy}
\resizebox{\columnwidth}{!}{%
\begin{tabular}{lccccccc}
\toprule
Training strategy & PixCorr & SSIM & Alex(2) & Alex(5) & Inc. & CLIP & SwAV$\downarrow$ \\
\midrule
\method~(0.1× encoder LR) & \textbf{.2907} & \textbf{.3994} & \textbf{.9430} & \textbf{.9697} & \textbf{.8636} & \textbf{.8426} & \textbf{.4625} \\
Encoder frozen & .2572 & .3991 & .9141 & .9523 & .8225 & .8090 & .4730 \\
Joint training & .1998 & .3697 & .8821 & .9300 & .8102 & .7769 & .4922 \\
Same LR, encoder unfrozen & .2544 & .3617 & .9069 & .9483 & .8255 & .8068 & .4792 \\
\bottomrule
\end{tabular}
}
\end{table}

\subsection{Test-Time Temporal Shift and Metric Diagnostics}
\label{app:recon_diagnostics}

\paragraph{Protocol.}
We use test-time temporal shifts as a downstream stress test of the temporal information retained
by each encoder. For Subject 8, we keep the Stage-1 alignment checkpoints and the Stage-2 VAR
checkpoint at epoch 150 fixed. We evaluate signed shifts
$\delta\in\{-24,-20,-16,-12,-8,-4,0,4,8,12,16,20,24\}$~ms with zero padding on the 250-Hz
EEG input. Positive $\delta$ shifts the signal toward later times, whereas negative $\delta$ shifts
it toward earlier times. The same 200 test images, generation configuration, and random seed are
used for all shifts.

\begin{figure*}[t]
  \centering
  \includegraphics[width=\textwidth]{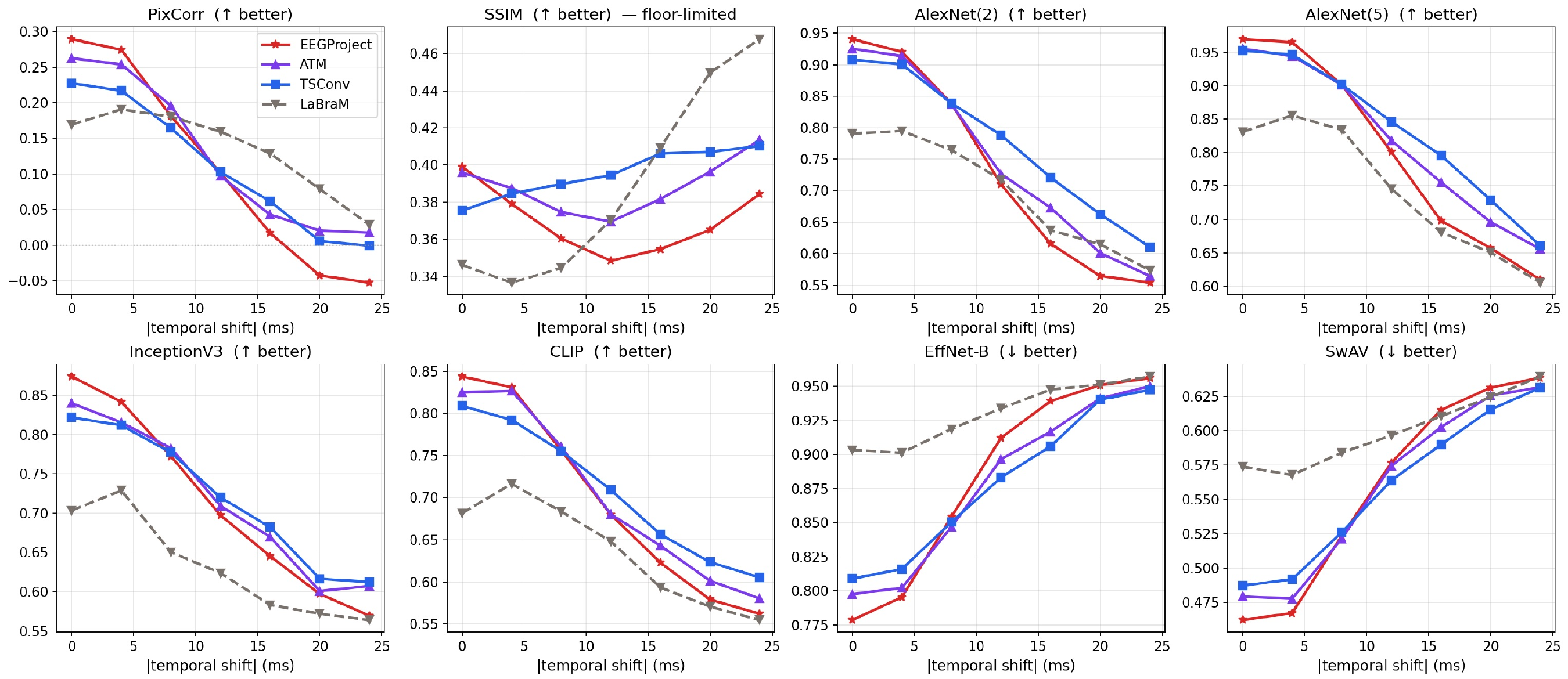}
  \caption{\textbf{Reconstruction metrics under test-time temporal shift.} Curves show the seven
  reconstruction metrics for EEGProject, ATM, TSConv, and LaBraM on Subject 8 at epoch 150 as the
  magnitude of the zero-padded input shift increases from $0$ to $24$~ms. Each point averages
  equal-magnitude earlier-time and later-time shifts. Higher is better except
  SwAV. EEGProject starts highest across the metrics and undergoes the steepest
  deterioration in PixCorr and the feature-based metrics, whereas SSIM is non-monotonic and is
  therefore interpreted as a diagnostic rather than in isolation.}
  \label{fig:e2c_recon_shift}
\end{figure*}

The resulting reconstruction curves are shown in Figure~\ref{fig:e2c_recon_shift}. The plot reports
the raw metric values across all tested shifts; higher is better except for SwAV. For visualization,
results at equal-magnitude positive and negative shifts are averaged, so the horizontal axis reports
shift magnitude.

\paragraph{Fine-grained temporal encoding under shift.}
At zero shift, EEGProject is the strongest of the four encoders on all seven reconstruction metrics
when the metric directions are taken into account. Increasing the shift produces the opposite
ordering in temporal sensitivity: EEGProject has the largest directional deterioration in PixCorr
and in the five feature-based metrics (AlexNet(2), AlexNet(5), InceptionV3, CLIP, and
SwAV). TSConv overtakes EEGProject on most of these metrics at approximately $8$--$12$~ms, and at
the largest tested shift EEGProject is the weakest or near-weakest encoder. The clean-performance
ranking and the shift-sensitivity ranking therefore move in opposite directions. Together with the
weight-sharing and pooling/stride interventions in Appendix~\ref{app:temporal_analysis}, this
stress test provides downstream evidence that maintaining fine-grained temporal encoding is useful
for the encoder's reconstruction performance. It should be read as controlled supporting evidence on one
subject and one reconstruction run, rather than as a standalone causal test.
Appendix~\ref{app:shift_augmented} isolates the contribution of the position-specific
parameterization to this pattern.

\begin{figure*}[t]
  \centering
  \includegraphics[width=\textwidth]{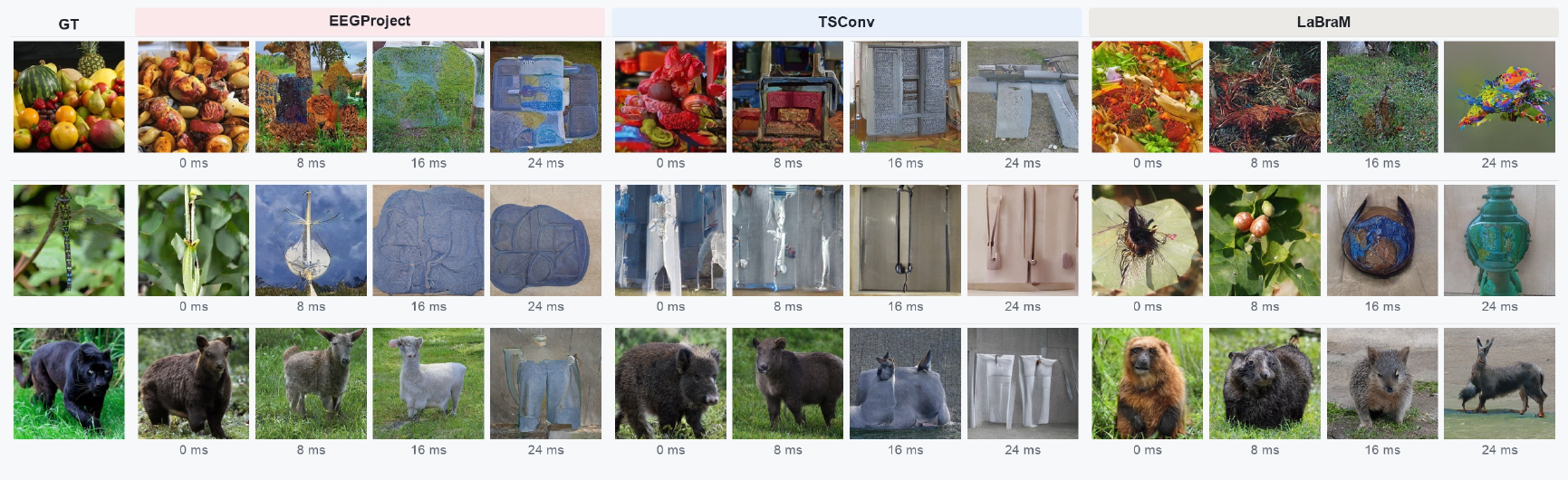}
  \caption{\textbf{Qualitative reconstructions under test-time temporal shift.} The left column
  shows the ground truth, followed by EEGProject, TSConv, and LaBraM reconstructions at $0$, $8$,
  $16$, and $24$~ms input shift. Each row is a selected test example; the labels below the
  reconstructions indicate the shift magnitude.}
  \label{fig:qual_encoder_shift}
\end{figure*}

\begin{figure*}[t]
  \centering
  \includegraphics[width=\textwidth]{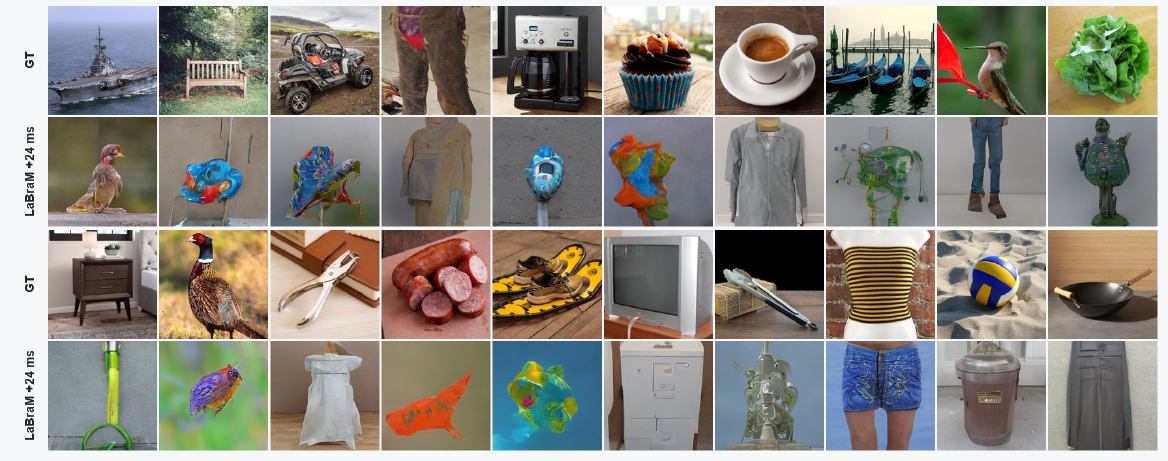}
  \caption{\textbf{LaBraM reconstructions at the maximum shift.} The four rows alternate ground
  truth and LaBraM reconstruction after a $24$~ms (six-sample) zero-padded input shift. The upper
  and lower pairs of rows show selected examples from different portions of the test set. The
  qualitative mismatch illustrates why a higher SSIM under shift need not imply better stimulus
  correspondence.}
  \label{fig:qual_labram_shift}
\end{figure*}

Figure~\ref{fig:qual_encoder_shift} visualizes this pattern with selected test examples. The
zero-shift reconstructions preserve more of the target content for EEGProject, while increasing
the shift progressively replaces stimulus-specific content with unrelated but visually plausible
structures. Figure~\ref{fig:qual_labram_shift} shows the same diagnostic at the maximum shift for
additional LaBraM examples.

\paragraph{An unexpected SSIM diagnostic.}
SSIM~\citep{wang2004ssim} does not follow the degradation pattern above. It is non-monotonic under the same temporal
perturbation: relative to its own zero-shift value, SSIM increases by $9.3\%$ for TSConv and
$35.1\%$ for the diagnostic LaBraM run at $24$~ms, even though PixCorr and the feature-based
metrics deteriorate. EEGProject's SSIM also recovers after an initial decrease, but remains below
its zero-shift value at the endpoint. This divergence is consistent with SSIM's emphasis on local
luminance, contrast, and structural statistics: an output can retain locally natural-looking
statistics without preserving the stimulus-specific content. Similar discrepancies have been reported
in visual brain decoding: \citet{park2026seed} show that SSIM can overrate semantically incorrect
reconstructions, while \citet{scotti2023reconstructing} report higher SSIM for blurry reconstructions
lacking high-level semantic content than for their full model. We therefore report SSIM together
with pixel- and feature-based criteria and do not use it alone as evidence of reconstruction
quality.

\subsection{Shift-Augmented Training: The Cost of Temporal Invariance}
\label{app:shift_augmented}

EEGProject uses position-specific temporal weights, raising the question of whether its test-time
shift sensitivity merely reflects its parameterization or a genuine dependence on precise temporal
alignment. To distinguish these explanations, we apply training-time temporal jitter while keeping
the architecture unchanged, and examine whether shift tolerance improves without sacrificing clean
decoding performance.

On Subject 8, we use circular shifts with half-widths of $\pm\{8,20,40,80\}$~ms and a jitter-free
control. \rev{The jitter-free control is an independent five-seed run trained inside the jitter
pipeline, with zero-shift time-shift augmentation instead of the moving-average EEG augmentation of
Appendix~\ref{app:implementation_details}; it therefore differs from the 84.20\% reference of
Table~\ref{tab:alignment_branch_retrieval} in configuration as well as in runs.} We compare EEGProject with TSConv and assess EEGProject's clean retrieval, test-time shift
tolerance, and reconstruction. Clean fused retrieval is reported over five seeds; cross-encoder
comparisons, shift probes, and reconstruction use one run per condition. Reconstruction follows the
Stage-2 protocol of Table~\ref{tab:temporal_interventions} and is evaluated at epoch 150.

\begin{table}[t]
\centering
\caption{\textbf{Cross-encoder retrieval under training-time temporal jitter on Subject 8.} Entries
are zero-shift 200-way Top-1 accuracy (\%) from one run per condition for the high- and low-level
branches.}
\label{tab:shift_augmented_cross_encoder}
\begin{tabular}{lrrrr}
\toprule
Training jitter & \multicolumn{2}{c}{EEGProject} & \multicolumn{2}{c}{TSConv} \\
\cmidrule(lr){2-3}\cmidrule(lr){4-5}
 & High & Low & High & Low \\
\midrule
None (control) & 72.0 & 79.0 & 68.5 & 71.0 \\
$\pm 8$~ms & 75.0 & 78.5 & 66.0 & 66.0 \\
$\pm 20$~ms & 69.0 & 69.0 & 56.5 & 58.0 \\
$\pm 40$~ms & 59.5 & 60.0 & 43.5 & 45.5 \\
$\pm 80$~ms & 51.0 & 47.5 & 27.0 & 30.0 \\
\bottomrule
\end{tabular}
\end{table}

EEGProject outperforms TSConv on both retrieval branches at every jitter level
(Table~\ref{tab:shift_augmented_cross_encoder}). Its high-level advantage increases from 3.5
percentage points without jitter to 24.0 points at $\pm80$~ms, showing that its advantage persists
under training-time temporal perturbations.

\begin{table}[h]
\centering
\caption{\textbf{Cost of shift-augmented training on Subject 8.} Zero-shift 200-way fused Top-1
retrieval accuracy (\%), mean $\pm$ std over five fixed seeds. ``Ret.@24'' is the $24$~ms value
relative to the same arm's zero-shift value in the single-run shift probe of
Table~\ref{tab:shift_augmented_probe}.}
\label{tab:shift_augmented_retrieval}
\begin{tabular}{lccc}
\toprule
Training jitter & Top-1 & $\Delta$ & Ret.@24 \\
\midrule
None (control) & $85.6\pm1.14$ & --- & 3.4\% \\
$\pm 8$~ms & $83.7\pm0.84$ & $-1.9$ & 10.2\% \\
$\pm 20$~ms & $79.4\pm1.75$ & $-6.2$ & 63.1\% \\
$\pm 40$~ms & $67.1\pm2.92$ & $-18.5$ & 100.4\% \\
$\pm 80$~ms & $56.3\pm2.68$ & $-29.3$ & 92.5\% \\
\bottomrule
\end{tabular}
\end{table}

\begin{table}[h]
\centering
\caption{\textbf{Test-time shift probe for shift-augmented arms on Subject 8.} Rows are training
jitter half-widths; columns are test-time zero-padded shifts. Entries are 200-way fused Top-1
retrieval accuracy (\%), single run, so the zero-shift column differs from the five-seed means in
Table~\ref{tab:shift_augmented_retrieval}.}
\label{tab:shift_augmented_probe}
\resizebox{\columnwidth}{!}{%
\begin{tabular}{lccccccc}
\toprule
Training jitter & $0$ & $4$ & $8$ & $12$ & $16$ & $20$ & $24$~ms \\
\midrule
None (control) & 88.00 & 73.25 & 42.50 & 17.00 & 8.25 & 4.00 & 3.00 \\
$\pm 8$~ms & 86.00 & 84.00 & 79.75 & 65.25 & 41.75 & 18.50 & 8.75 \\
$\pm 20$~ms & 78.50 & 79.00 & 78.00 & 75.00 & 72.00 & 65.50 & 49.50 \\
$\pm 40$~ms & 67.50 & 67.50 & 67.75 & 68.50 & 66.75 & 67.25 & 67.75 \\
$\pm 80$~ms & 56.50 & 55.25 & 55.25 & 53.25 & 52.75 & 52.25 & 52.25 \\
\bottomrule
\end{tabular}%
}
\end{table}

\begin{table}[h]
\centering
\caption{\textbf{Reconstruction under shift-augmented training on Subject 8.} One Stage-2 run per
arm, evaluated at epoch 150. The control row is the \method entry of Table~\ref{tab:recon}. Higher
is better except SwAV ($\downarrow$).}
\label{tab:shift_augmented_recon}
\resizebox{\columnwidth}{!}{%
\begin{tabular}{lccccccc}
\toprule
Training jitter & PixCorr & SSIM & Alex(2) & Alex(5) & Inc. & CLIP & SwAV$\downarrow$ \\
\midrule
None (control) & .2907 & .3994 & .9430 & .9697 & .8636 & .8426 & .4625 \\
$\pm 8$~ms & .2596 & .3903 & .9346 & .9648 & .8428 & .8286 & .4557 \\
$\pm 20$~ms & .1925 & .3842 & .8812 & .9323 & .8194 & .8097 & .4850 \\
$\pm 40$~ms & .1889 & .3841 & .8884 & .9337 & .7768 & .7911 & .5022 \\
$\pm 80$~ms & .1776 & .3701 & .8798 & .9125 & .7796 & .7760 & .5018 \\
\bottomrule
\end{tabular}%
}
\end{table}

Jitter training improves shift tolerance at the cost of clean performance
(Tables~\ref{tab:shift_augmented_retrieval} and~\ref{tab:shift_augmented_probe}). At $\pm40$~ms,
retrieval is nearly constant across test-time shifts of 0--24~ms, but clean accuracy drops from
$85.6\pm1.14\%$ to $67.1\pm2.92\%$. Mild jitter ($\pm8$~ms) costs only 1.9 percentage points, yet
retains just $10.2\%$ of its zero-shift accuracy at a 24~ms test-time shift. Reconstruction also
degrades: $\pm8$~ms jitter lowers six of seven metrics, and jitter of $\pm20$~ms or more yields worse
values than the control on all seven metrics (Table~\ref{tab:shift_augmented_recon}).
We also tried alternative optimization strategies, but these did not improve performance under
jitter-augmented training.

These results argue against a purely parameterization-based explanation of test-time shift
sensitivity: training-time jitter substantially reduces this sensitivity, but at the cost of clean
retrieval and reconstruction performance. Thus, precise temporal alignment at a scale of tens of
milliseconds contributes information used for decoding, rather than merely reflecting an incidental
sensitivity to fixed sample positions. Architecture and parameter count remain unchanged, and
circular shifts preserve input samples.

\subsection{Generator Choice and Computational Cost}
\label{app:efficiency}

We use VAR because its explicit coarse-to-fine stages provide distinct locations for
Hierarchy-Consistent Injection. All routing controls in Table~\ref{tab:injection_consistency} use
the same VAR backbone and differ only in the conditioning features and their routes. Differences
within that table therefore isolate hierarchy-consistent conditioning rather than a change of
generator family.

For computational context, \method contains 328 M trainable parameters out of 437 M total; the
remaining parameters belong to the frozen VAE tokenizer. On one NVIDIA H100 (80GB) with batch size
32, a training batch requires 37.14 TFLOPs for the combined forward and backward passes (1.16
TFLOPs per sample), and 150 epochs take approximately 8.5 hours. Our adapted diffusion generator
contains 236 M trainable parameters and requires 21.87 TFLOPs per denoiser pass for the same batch
size (0.68 TFLOPs per sample step).

At inference, VAR follows a fixed token-upscaling chain requiring 31.82 TFLOPs per batch (0.99
TFLOPs per sample); generating the 200 test images takes about 20 seconds. The adapted diffusion
generator uses 50 denoising steps, requiring 693.11 TFLOPs per batch (21.66 TFLOPs per sample) and
about 40 minutes for the same 200 images. In our setting, VAR therefore provides the coarse-to-fine
structure required by Hierarchy-Consistent Injection while substantially reducing inference time
relative to the adapted diffusion decoder.

\subsection{Limitations}
\label{app:limitations}

Our study has three main limitations. First, most mechanistic encoder analyses are conducted on
Subject 8. The encoder comparison and the bidirectional interventions are replicated on Subjects 5
and 9 (Appendix~\ref{app:cross_subject_interventions}), but the temporal-generalization,
attribution, test-time shift, and jitter analyses remain single-subject, and the ten-subject
evaluation does not by itself establish that the same mechanism is invariant across individuals.
Second, \rev{besides THINGS-EEG, we evaluate only two subjects of Alljoined-1.6M
(Appendix~\ref{app:alljoined}), and held-out-subject evaluation is left to future work.} Finally, EEG-CAM
provides qualitative evidence about image-space emphasis and does not by itself establish a causal
neural mechanism.

\clearpage
\section{Additional Controls and Cross-Dataset Evaluation}
\label{app:rebuttal}

This appendix reports additional controls and cross-dataset evaluations. Unless stated otherwise,
experiments use Subject 8 and the protocols of Appendix~\ref{sec:appendix}; values are
mean$\pm$sample SD over training seeds, and retrieval is 200-way Top-1/Top-5 accuracy (\%).

\subsection{Encoder Ranking under z-score Normalization}
\label{app:zscore}

We replace MVNN with channel-wise z-score normalization of the raw EEG and retrain all four
encoders of Table~\ref{tab:encoder_comparison}, keeping everything else fixed (three seeds;
Table~\ref{tab:zscore}). EEGProject still has the best fused Top-1 (+5.17 points over TSConv and
+11.33 over ATM), and LaBraM remains the weakest; only TSConv and ATM swap places. MVNN raises every
encoder but is not the source of EEGProject's lead. LaBraM stays at 21.50\%, so its low result is not
specific to MVNN either.

\begin{table}[h]
\centering
\caption{\textbf{Encoder comparison with z-score input normalization on Subject 8.} Three seeds.
The last column repeats the MVNN fused Top-1 of Table~\ref{tab:encoder_comparison}.}
\label{tab:zscore}
\resizebox{\columnwidth}{!}{%
\begin{tabular}{lccccc}
\toprule
Encoder & High Top-1 & Low Top-1 & Fusion Top-1 & Fusion Top-5 & MVNN Fusion Top-1 \\
\midrule
EEGProject & $64.00\pm1.73$ & $36.17\pm10.77$ & $\mathbf{72.50\pm1.80}$ & $93.50\pm0.87$ & 84.20 \\
TSConv & $56.17\pm1.89$ & $50.33\pm3.75$ & $67.33\pm3.75$ & $93.67\pm1.44$ & 79.30 \\
ATM & $48.33\pm0.76$ & $44.67\pm1.04$ & $61.17\pm2.75$ & $89.67\pm2.02$ & 81.20 \\
LaBraM & $25.17\pm2.31$ & $9.50\pm1.80$ & $21.50\pm0.87$ & $53.00\pm3.50$ & 23.50 \\
\bottomrule
\end{tabular}%
}
\end{table}

\subsection{ATM Attention Diagnostics}
\label{app:atm_attention}

For every example, head, and query we compute the total variation from uniform,
$\mathrm{TV}(A,U)=\tfrac12\sum_k|A_k-1/18|$, before any averaging, so selective rows cannot cancel.
Electrode queries are near uniform under both normalizations (Table~\ref{tab:atm_attention}).
The exception is the subject-token query: in the high-level branch, one or two heads per seed are
nearly one-hot (TV 0.90--0.94). Selective attention therefore exists, but on the subject token rather
than across electrodes. Replacing all attention probabilities, including these heads, with $1/18$ at
inference (values, projections, and residuals unchanged) changes fused Top-1 by at most 1.5 points.
Since the same pattern holds under z-score inputs, the near-uniform attention is not caused by MVNN;
the attention design itself learns little cross-electrode selectivity in this setting.

\begin{table}[h]
\centering
\caption{\textbf{ATM electrode attention on Subject 8.} Normalized entropy (1 = uniform) and mean
per-row TV of electrode queries for the high-/low-level branches, and fused Top-1 with the learned
versus uniform attention. One row per training seed.}
\label{tab:atm_attention}
\begin{tabular}{lccc}
\toprule
Normalization & Entropy (H / L) & TV (H / L) & Fusion Top-1: learned $\rightarrow$ uniform \\
\midrule
MVNN, seed 1 & 0.987 / 0.983 & 0.051 / 0.075 & 78.5 $\rightarrow$ 79.0 \\
MVNN, seed 2 & 0.994 / 0.987 & 0.038 / 0.069 & 80.0 $\rightarrow$ 81.0 \\
z-score, seed 1 & 0.987 / 0.992 & 0.049 / 0.041 & 64.0 $\rightarrow$ 62.5 \\
z-score, seed 2 & 0.988 / 0.994 & 0.049 / 0.035 & 58.5 $\rightarrow$ 58.0 \\
z-score, seed 3 & 0.987 / 0.993 & 0.049 / 0.039 & 61.0 $\rightarrow$ 60.5 \\
\bottomrule
\end{tabular}
\end{table}

\subsection{Width- and Capacity-Matched Alignment Controls}
\label{app:capacity_controls}

The deployed branches differ in EEG width ($D_H=1024$, $D_L=1536$). Table~\ref{tab:capacity_controls}
reports equal-width H+L models and two L+L ensembles, which use two independent low-level branches
with the low-level targets and augmentations (five seeds). Parameter counts include both EEG encoders
and the four alignment projectors; the original H+L model has 16.922M. The 1271-wide L+L matches
this within 0.004\%. At equal width 1024, the high-level, low-level, and fused Top-1 are
68.10/73.70/83.20\%. The smaller H+L model exceeds both L+L controls by 8--9 points, so width or
parameter count does not explain the gain from complementary targets.

\begin{table}[h]
\centering
\caption{\textbf{Width- and capacity-matched controls on Subject 8.} Five seeds.}
\label{tab:capacity_controls}
\begin{tabular}{lccc}
\toprule
Targets & EEG widths & Parameters & Fusion Top-1 \\
\midrule
H+L & 1024 / 1024 & 13.171M & $83.20\pm1.68$ \\
H+L & 1536 / 1536 & 20.673M & $81.60\pm6.26$ \\
L+L & 1271 / 1271 & 16.921M & $74.10\pm2.27$ \\
L+L & 1024 / 1536 & 17.184M & $74.90\pm2.04$ \\
\bottomrule
\end{tabular}
\end{table}
\subsection{Single-Layer Low-Level Targets}
\label{app:layer_depth}

To test whether choosing a better single layer could replace fusion, we keep the full model and its
training protocol and replace only the low-level target with the GAP feature of one RN50 stage
(layer 1, 2, or 3; five seeds; Table~\ref{tab:layer_depth}). The low-level EEG width stays at 1536,
so only the target changes. Intermediate targets decode well: layer 3 alone (73.90\%) already
exceeds the final image embedding used by the high-level branch (71.20\%). The best single layer,
however, remains 10.3 points below fusion (84.20\%), and fusing the high-level branch with any single
layer improves on that layer alone. Among the tested targets, the concatenated layer-2/3 target is the
best both alone and fused. Optimizing the depth of a single target therefore does not replace the
fusion of complementary targets.

\begin{table}[h]
\centering
\caption{\textbf{Single-layer low-level targets on Subject 8.} Five seeds. Fusion combines each
low-level target with the unchanged high-level branch. The last two rows repeat
Table~\ref{tab:alignment_branch_retrieval}.}
\label{tab:layer_depth}
\begin{tabular}{lcc}
\toprule
Low-level target & Low-level Top-1 & Fusion Top-1 \\
\midrule
GAP(layer1) & $44.40\pm3.09$ & $75.80\pm1.30$ \\
GAP(layer2) & $58.20\pm2.08$ & $78.60\pm1.34$ \\
GAP(layer3) & $73.90\pm3.60$ & $81.70\pm2.30$ \\
{[GAP(layer2); GAP(layer3)]} (\method) & $\mathbf{77.60\pm1.52}$ & $\mathbf{84.20\pm0.91}$ \\
\midrule
High-level only (final embedding) & $71.20\pm2.05$ & -- \\
\bottomrule
\end{tabular}
\end{table}

\subsection{What the Two Branches Encode}
\label{app:branch_evidence}

\paragraph{Error overlap.}
Across the five Subject-8 models, an average of 22.0 of 200 test images are retrieved at Top-1 only
by the high-level branch and 34.4 only by the low-level branch (120.4 by both, 23.2 by neither). The
high-level branch correctly retrieves 48.8\% of the low-level branch's errors, and the low-level
branch 59.9\% of the high-level branch's errors, consistent with the fusion gain.

\paragraph{Perturbations of the frozen visual targets.}
We match perturbed test images to the 200 original images using the frozen RN50 targets alone
(no EEG). After $8\times8$ patch shuffling, identification Top-1 is 37.0\% for the high-level and
96.5\% for the low-level target; after Gaussian blur ($\sigma=4$) it is 34.5\% and 15.5\%. The
low-level target is nearly invariant to shuffling and sensitive to blur, so it is better described as
local texture/edge information than as spatial structure.

\paragraph{Perturbations through the deployed retrieval pipeline.}
We pass the same perturbations through branch-specific augmentation pooling, projection, and cosine
scoring, and retrieve with EEG before and after Stage-2 fine-tuning (Table~\ref{tab:branch_perturb}).
Under blur the high-level branch retrieves better than the low-level branch, and under shuffling the reverse holds. The
interaction $(H_{\text{blur}}-H_{\text{shuffle}})-(L_{\text{blur}}-L_{\text{shuffle}})$ is 29.5 points
before fine-tuning and stays positive after it (23.0 points, and 12.5 for a second Stage-2 seed). In
the deployed score, the blur and low-resolution augmentations of the high-level branch add blur
invariance. Target layer and augmentations thus jointly make the high-level branch lean toward global
configuration and the low-level branch toward local texture and edges.

\begin{table}[h]
\centering
\caption{\textbf{Perturbation sensitivity of the deployed retrieval on Subject 8.} 200-way EEG
Top-1 (\%) against perturbed test galleries, before and after Stage-2 fine-tuning.}
\label{tab:branch_perturb}
\begin{tabular}{lcccc}
\toprule
Perturbation & Before, High & Before, Low & After, High & After, Low \\
\midrule
$8\times8$ patch shuffle & 17.5 & 35.5 & 16.0 & 34.0 \\
Gaussian blur, $\sigma=4$ & 47.5 & 36.0 & 44.0 & 39.0 \\
\bottomrule
\end{tabular}
\end{table}

\paragraph{Probes.}
We fit ridge probes on the 512-dimensional EEG embeddings of one paired model before and after
Stage-2 fine-tuning, training on the 1,654 training concepts and testing on the 200 held-out concepts
(CSLB: 383/70 concepts with feature norms). Table~\ref{tab:branch_probes} reports targets with an
a-priori level: low-level image statistics (Sobel edge statistics and VGG16 relu1\_1 Gram texture) and
high-level conceptual knowledge (CSLB functional and encyclopaedic features). The low-level targets
are decoded better by the low-level branch at both stages, and both high-level targets are decoded
better by the high-level branch at both stages.
These preferences are mild, with high/low differences in Pearson $r$ of at most 0.05: the branches
share much information rather than forming exclusive subspaces. The conclusion of
Sec.~\ref{sec:result_alignment} is unchanged: the two alignments are complementary, and fusion
(84.2\%) exceeds either branch (71.2/77.6\%).

\begin{table}[h]
\centering
\caption{\textbf{Probes for targets with an a-priori level on Subject 8.} Pearson $r$ between ridge-probe
predictions and targets on held-out concepts, averaged over target dimensions (number of dimensions in
parentheses). The higher branch at each stage is in bold.}
\label{tab:branch_probes}
\begin{tabular}{llcccc}
\toprule
& & \multicolumn{2}{c}{Before Stage 2} & \multicolumn{2}{c}{After Stage 2} \\
\cmidrule(lr){3-4}\cmidrule(lr){5-6}
Prior & Probe target & High & Low & High & Low \\
\midrule
\multirow{2}{*}{High} & CSLB functional features (13) & \textbf{.288} & .286 & \textbf{.327} & .297 \\
 & CSLB encyclopaedic features (20) & \textbf{.193} & .170 & \textbf{.215} & .200 \\
\midrule
\multirow{2}{*}{Low} & Sobel edge statistics (40) & .630 & \textbf{.641} & .632 & \textbf{.644} \\
 & VGG16 relu1\_1 Gram texture (32 PCs) & .329 & \textbf{.334} & .332 & \textbf{.336} \\
\bottomrule
\end{tabular}
\end{table}

\subsection{Routing on Subject 6}
\label{app:routing_s6}

Table~\ref{tab:routing_s6} repeats the routing comparison of Table~\ref{tab:injection_consistency} on
Subject 6. The proposed routing leads on six of seven metrics; AlexNet(2) is slightly lower than for
the controls.

\begin{table}[h]
\centering
\caption{\textbf{Decoder injection consistency on Subject 6.} Higher is better except SwAV
($\downarrow$). The first row is the Subject-6 entry of Table~\ref{tab:recon_ours_all}.}
\label{tab:routing_s6}
\resizebox{0.9\columnwidth}{!}{%
\begin{tabular}{lccccccc}
\toprule
Routing & PixCorr & SSIM & Alex(2) & Alex(5) & Inc. & CLIP & SwAV$\downarrow$ \\
\midrule
High$\rightarrow$SOS, Low$\rightarrow$AdaLN & \textbf{.2515} & \textbf{.3478} & .9100 & \textbf{.9464} & \textbf{.8357} & \textbf{.8027} & \textbf{.4810} \\
High$\rightarrow$SOS+AdaLN & .2334 & .3435 & .9104 & .9438 & .8220 & .7956 & .4930 \\
Swapped routes & .2307 & .3469 & .9119 & .9382 & .8058 & .7984 & .4933 \\
High+Low$\rightarrow$both & .2334 & .3467 & \textbf{.9123} & .9463 & .7888 & .7994 & .4892 \\
\bottomrule
\end{tabular}%
}
\end{table}

\subsection{Cross-Dataset Evaluation on Alljoined-1.6M}
\label{app:alljoined}

Alljoined-1.6M~\citep{xu2025alljoined} is an independently recorded EEG dataset that uses the
THINGS-EEG images with consumer-grade 32-channel EEG, which has lower signal-to-noise ratio than
THINGS-EEG. We evaluate 200-way within-subject retrieval on Subjects 1 and 14 (three seeds;
Table~\ref{tab:alljoined}), following the setting of our THINGS-EEG experiments (17 posterior
channels, 1-s window, and the same visual targets). \method reaches 11.83/26.50\% fused Top-1, versus
7.8/13.5\% for NeuroBridge as reported by~\citet{zhou2026proca}; on Subject 1 it also exceeds every
method reported there (best 10.8\%).

We also repeat the bidirectional interventions of Table~\ref{tab:temporal_interventions} within each
architecture. Coarsening EEGProject with 204-ms input smoothing lowers Top-1 on both subjects
($-1.83$ and $-2.67$ points). Applying the same TSConv refinement (pooling window and stride
20/4~ms) raises Top-1 on both subjects ($+0.50$ and $+5.50$ points), with a small gain on Subject 1.
Both intervention directions therefore reproduce the THINGS-EEG pattern.

\begin{table}[h]
\centering
\caption{\textbf{Alljoined-1.6M within-subject retrieval.} 200-way fused Top-1 (\%), mean $\pm$
SD over three seeds. NeuroBridge values are as reported by~\citet{zhou2026proca}. ``Temporal setup''
gives smoothing / weight grid as in Table~\ref{tab:temporal_interventions}; interventions are compared
within each architecture.}
\label{tab:alljoined}
\begin{tabular}{llcc}
\toprule
Encoder & Temporal setup & Subject 1 & Subject 14 \\
\midrule
NeuroBridge~\citep{zhang2026neurobridge} & reported & 7.8 & 13.5 \\
\midrule
EEGProject (\method) & None / 4 ms & $11.83\pm1.76$ & $26.50\pm3.46$ \\
EEGProject & 204 ms / 4 ms & $10.00\pm1.32$ & $23.83\pm1.76$ \\
\midrule
TSConv & 204 ms / 20 ms & $10.67\pm0.76$ & $24.17\pm1.53$ \\
TSConv & 20 ms / 4 ms & $11.17\pm2.02$ & $29.67\pm0.58$ \\
\bottomrule
\end{tabular}
\end{table}

\subsection{Implementation of the Temporal Controls}
\label{app:temporal_controls}

The controls in Table~\ref{tab:temporal_interventions} keep the $17\times250$ input (4-ms samples),
the targets, the objective, and the training protocol fixed; only the encoder changes. Code for all
controls is available in our code repository.

\paragraph{Input smoothing (EEGProject).} Each channel is replaced by a centered 51-sample (204-ms)
moving average with stride 1 before the unchanged EEGProject, so the parameters are unchanged.

\paragraph{Weight sharing (EEGProject).} The first-layer time weights are tied within
non-overlapping blocks of $k$ samples, $W_1[:,c,t]=U[:,c,\lfloor t/k\rfloor]$, and the rest of
EEGProject is unchanged; $k=1$ recovers EEGProject, and $k=10$ gives the 40-ms setting.

\paragraph{TSConv window and stride.} The average pooling after TSConv's temporal convolution uses a
window of $W$ samples and a stride of $S$ samples. The original TSConv uses $W=51$, $S=5$
(204/20~ms); the refinements change only $W$ and $S$, down to $W=5$, $S=1$ (20/4~ms).

\paragraph{Relation to input downsampling and low-pass filtering.}
The two coarsening controls coincide with operations on the input: smoothing is a low-pass filter,
and weight sharing is equivalent to block-average downsampling. They are, however, used to test how
the encoder aggregates time, not to degrade the signal. All encoders receive the same
$17\times250$ input, and TSConv's original pooling ($W=51$, $S=5$) already applies a 204-ms average
and five-fold subsampling inside the network. The refinement direction changes only the encoder:
with the input unchanged, reducing $W$ and $S$ raises TSConv's Top-1 from 79.3 to 84.6\%. An operation
on the input can only remove information and cannot produce this gain. Together, the two directions
test whether an encoder exploits temporal detail that is already present in the input, which is how
Sec.~\ref{sec:encoder_analysis} defines fine-grained temporal encoding.

\section{AI Use Statement}
\label{app:ai_use}

We used generative AI tools to assist with translation and to edit
the manuscript to improve readability.

The authors reviewed all AI-assisted text. We checked translations and
language edits against the original text for accuracy in terminology,
numerical values, and meaning. We take responsibility for the final
content of this work, including text, claims, and artifacts produced
with the assistance of generative AI.

\end{document}